\documentclass{midl} 

\makeatletter
\renewcommand\ps@jmlrtps{%
  \let\@mkboth\@gobbletwo
  \def\@oddhead{\scriptsize Preprint. December 2026.\hfill}%
  \let\@evenhead\@oddhead
  \def\@oddfoot{\@titlefoot}%
  \let\@evenfoot\@oddfoot
}
\makeatother

\usepackage{mwe} 
\usepackage{booktabs}
\usepackage{chngcntr}
\usepackage{float}
\usepackage{titletoc}
\usepackage{bbm}
\usepackage{rotating}

\usepackage{tcolorbox}

\newtcolorbox{takeaway}{
  colback=black!3,
  colframe=black!25,
  boxrule=0.4pt,
  arc=0pt,
  boxsep=0pt,
  left=5pt,
  right=5pt,
  top=4pt,
  bottom=4pt,
  before skip=4pt,
  after skip=4pt,
  before upper={\textbf{$\Rightarrow$}\ }
}

\title[Concept-Level Scaling Laws For Medical Text-to-Image Generative Models]{Concept-Level Scaling Laws For\\ Medical Text-to-Image Generative Models}

\author{\Name{Stefania Moroianu\nametag{$^{1}$}} \Email{slmoro@stanford.edu}\\
\Name{Magdalini Paschali\nametag{$^{1}$}} \Email{magda.paschali@stanford.edu}\\
\Name{Dennis Hein\nametag{$^{1}$}} \Email{heind@stanford.edu}\\
\Name{Malte Jensen\nametag{$^{1}$}} \Email{mekj@stanford.edu}\\
\Name{Mehdi Cherti\nametag{$^{2}$}} \Email{m.cherti@fz-juelich.de}\\
\Name{Jenia Jitsev\nametag{$^{2}$}} \Email{j.jitsev@fz-juelich.de}\\
\Name{Roxana Daneshjou\nametag{$^{1}$}} \Email{roxanad@stanford.edu}\\
\Name{Curtis Langlotz\nametag{$^{1}$}} \Email{langlotz@stanford.edu}\\
\Name{Christian Bluethgen\nametag{$^{1}$}} \Email{bluethgen@stanford.edu}\\
\Name{Akshay Chaudhari\nametag{$^{1}$}} \Email{akshaysc@stanford.edu}\AND
\addr $^{1}$ Stanford Center for Artificial Intelligence in Medicine and Imaging, Stanford University, USA \\
\addr $^{2}$ Juelich Supercomputing Center, Research Center Juelich (FZJ), Jülich, Germany \\
}

\begin{document}

\maketitle

\begin{abstract}
Text-to-image generative models are increasingly used to mitigate data scarcity in medical imaging.
Yet they must first learn to depict each finding from the same limited, imbalanced real data they are meant to supplement.
A single chest radiograph can contain several findings, or concepts, whose prevalence can differ by more than tenfold.
How well a generative model learns each concept, and how much training it needs, remains unknown.
We answer this question with, to our knowledge, the first concept-level scaling laws for medical text-to-image generation.
We measure training by concept exposure: the total number of images showing a concept that the model sees, counting repeats.
We fine-tune Stable Diffusion 3.5 Medium on eleven nested chest radiograph datasets of increasing size.
A panel of classifiers trained on real radiographs then measures how reliably synthetic images depict their prompted concepts (AUROC).
Across nine radiographic concepts, AUROC rises with exposure along sigmoid curves ($R^2 = 0.85$--$0.94$).
Fitted to eight training runs, these curves forecast learning in three runs they have never seen ($R^2 = 0.87$--$0.96$).
Surprisingly, required exposure does not track prevalence: emphysema (2.2\% prevalence) reaches real-image AUROC with a tenth of the exposure needed for pleural effusion (29.8\% prevalence).
Conditioning on concept keywords instead of full report impressions makes AUROC rise fastest at lower exposure for eight of nine concepts. 
Within the tested budgets, larger datasets offer no consistent advantage over further training on smaller datasets at matched compute.
High AUROC, however, is not enough: synthetic images still miss much of the variation in real radiographs (synthetic coverage 0.43--0.69 vs.\ 0.75--0.93 for real images).
Coverage should therefore be checked before synthetic images are used for augmentation.
These results make concept exposure a practical unit for planning and forecasting the training of medical generative models.
Code, model weights, and synthetic radiographs will be released at \url{https://stanfordmimi.github.io/cxr-concept-scaling/}.
\end{abstract}


\section{Introduction}
\label{sec:intro}


\subsection{Motivation}
Text-to-image generative models offer a promising way to mitigate data scarcity in medical imaging by expanding datasets with examples of rare conditions and underrepresented populations~\cite{Khosravi2025,Chen2026}.
In chest radiography (CXR), the focus of this study, synthetic images used for augmentation or pretraining have been shown to improve downstream diagnostic performance, generalization, and fairness~\cite{RoentGenBluethgen2024,Ktena2024,RoentGenV2Moroianu2025,Li2026}.
These benefits depend on how well generative models learn from finite, imbalanced collections of real image--report pairs.
A radiograph can contain several co-occurring findings (hereafter \textbf{concepts}, e.g., the presence of pleural effusion), each with its own prevalence~\cite{Johnson2019mimic,Irvin2019}. 
How much training each concept needs for reliable synthesis and whether that requirement can be predicted remain open questions.
We address these questions by deriving concept-level empirical scaling laws for medical text-to-image generation.

\subsection{Related Work}
Empirical scaling laws relate model performance to training data, model size, and compute~\cite{Hestness2017}; in language modeling, they are used to predict performance and to allocate fixed compute budgets~\cite{Kaplan2020,Hoffmann2022}.
For image generation, scaling studies span both diffusion and flow-matching transformers, relating training resources to loss, image fidelity, and text--image alignment on general-domain benchmarks~\cite{Peebles2023,esser2024scaling,Li2024,liang2026scaling,Chickering2026}.
These laws are defined over total data and compute and evaluated with aggregate metrics.
Whether similar laws govern individual concepts in medical image generation has, to our knowledge, not been examined.

Concept frequency, rather than dataset size alone, shapes what multimodal models learn: performance on individual concepts tracks how often they appear in pretraining data~\cite{udandarao2024no,Samuel2024}.
Medical datasets are markedly imbalanced~\cite{Holste2024}; in our training data, pleural effusion appears in 29.8\% of radiographs while emphysema in only 2.2\%, thus a model sees emphysema roughly 14 times less often during training.
With limited data, repetition adds a second dimension: in data-constrained language modeling, repeated passes over the same data remain useful despite diminishing returns~\cite{Muennighoff2026,Lovelace2026}.
Exposure to a concept therefore depends on both the number of unique examples in a dataset and the number of times each example is presented during training.
How a concept is described may also matter: caption content affects text--image alignment and learning in general-domain models~\cite{Li2024,Alhamoud2025}.
Yet medical text-to-image models are typically conditioned on report text as written~\cite{RoentGenBluethgen2024,perez-garcia_bond-taylor_radedit}, in which the target concept appears alongside negated findings and descriptive language, which is often noisy~\cite{Irvin2019,biovilt}.

Synthetic medical image evaluation is also more demanding than for natural images.
Realism alone does not make a synthetic radiograph useful: it must also depict the prompted concept and reflect the variation of real cases.
General-purpose metrics such as Fréchet Inception Distance~\cite{heusel2017gans} assess neither property directly, thus medical image generation requires specialized metrics to measure diagnostic alignment and coverage of real-image variation~\cite{Cronshaw2026,naeem20a,Zamzmi2025}.

\subsection{Contributions}
\begin{figure}[htb]
\centering
\includegraphics[width=\textwidth, trim=0 0 0 0]{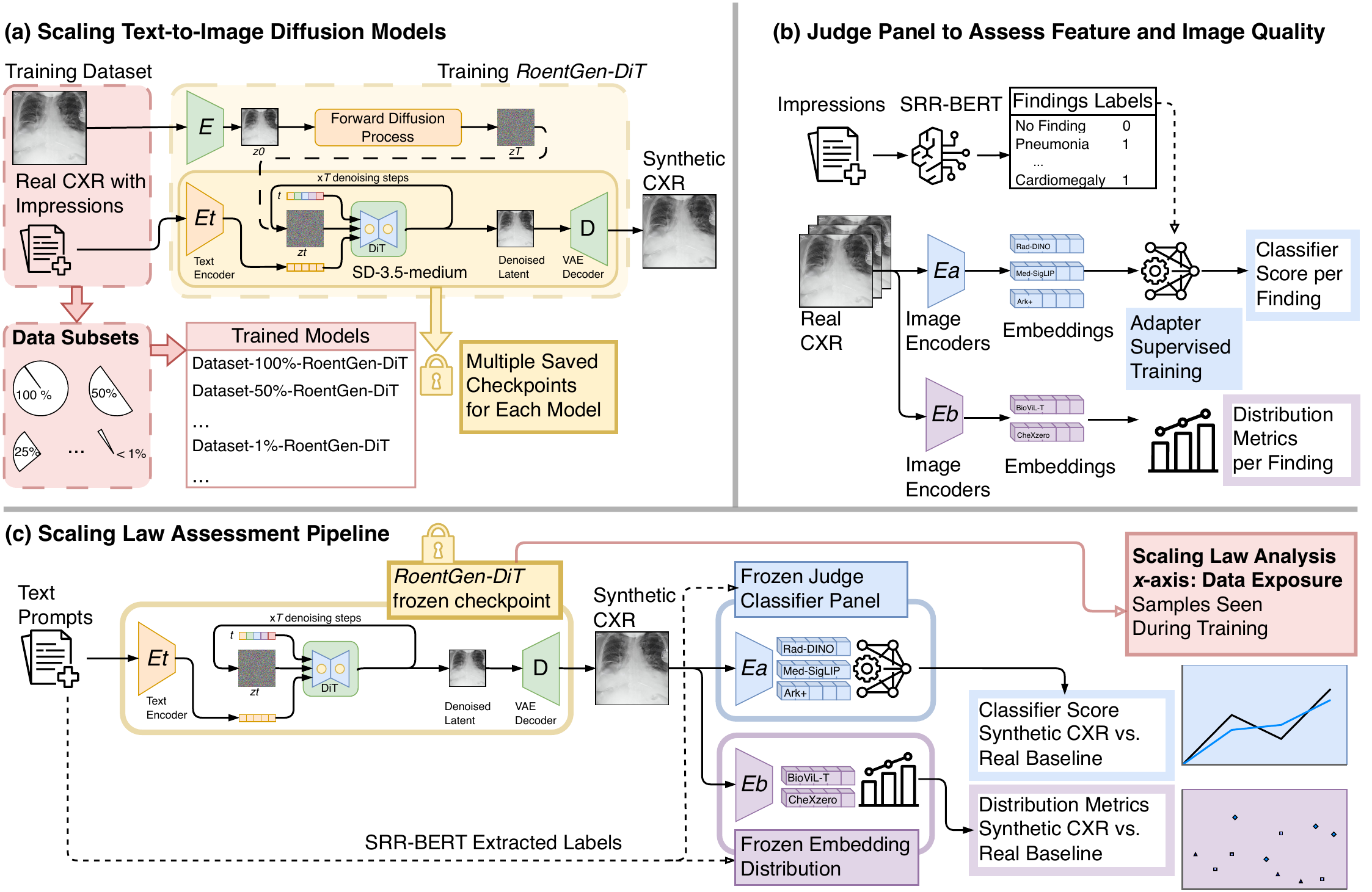}
\caption{Experimental Design: 
(a) A common pretrained generative model is fine-tuned on nested subsets of real image–report pairs, with checkpoints spanning multiple training epochs. 
(b) Diagnostic judges are trained on real images, while separate pretrained encoders provide distributional representations. 
(c) Synthetic radiographs generated from held-out prompts are evaluated against diagnostic and distributional real-image references. Synthetic image quality metrics are used to derive empirical scaling laws.
}
\label{fig:method}
\end{figure}

Figure~\ref{fig:method} summarizes our study design, spanning generative model training, synthetic image generation and evaluation, and scaling law curve fitting.
We quantify training by \textbf{concept exposure}: the number of concept-positive images seen during training, which grows with both dataset size and repeated passes over the same images.
We fine-tune Stable Diffusion 3.5 Medium on eleven nested CXR datasets of 375 to 384,476 image--report pairs and evaluate nine radiographic concepts with a judge panel of medical vision models.
In total, we train 22 models and generate and evaluate 256,872 synthetic radiographs, using approximately 1,000 GPU-hours on NVIDIA GH200.

We derive empirical concept-level scaling laws and establish four key results:\\
(1)~\textbf{Characterization.} For all nine concepts, diagnostic judge-panel AUROC rises from near chance through rapid improvement to a concept-specific plateau, closely fit by sigmoid curves ($R^2 = 0.85$--$0.94$). 
(2)~\textbf{Prediction.} Fitted to eight runs, our scaling laws predict the complete AUROC trajectories of three held-out runs across all nine concepts ($R^2 = 0.87$--$0.96$). Exposure carries this predictive power: dataset size adds little once exposure is known, and within the tested budgets, larger datasets offer no consistent advantage over repeated passes through smaller ones at matched compute.
(3)~\textbf{Prompt simplification.} 
Conditioning on concept keywords instead of full report impressions shifts the scaling curves toward lower exposure: rapid improvement occurs earlier for eight of nine concepts, by up to 3.8-fold, and five of the seven concepts that reach real-image AUROC under both formats do so with less exposure.
(4)~\textbf{Limits.} High AUROC does not imply complete coverage of real-image variation: at the largest exposure, synthetic coverage reaches only 0.43--0.69, against real-image references of 0.75--0.93, even where AUROC meets its reference.

Together, these results yield three practical recommendations: (i) budget training by concept exposure rather than dataset size alone; (ii) use fitted scaling curves to anticipate when each concept will be learned; and (iii) evaluate coverage alongside diagnostic alignment.
We release our code, model weights, all synthetic radiographs, and an interactive online explorer of every checkpoint-level metric and fitted curve.

\section{Methods}
\label{sec:methods}

\paragraph{Generative Model Training.}
We fine-tune Stable Diffusion 3.5 Medium~\cite{esser2024scaling} for text-conditioned chest radiograph generation (Figure~\ref{fig:method}a), building on the RoentGen and RoentGen-v2 approaches~\cite{RoentGenBluethgen2024,RoentGenV2Moroianu2025}.
All parameters of the multimodal diffusion transformer are updated, while the variational autoencoder and text encoders remain frozen.

We use chest radiographs from MIMIC-CXR~\cite{Johnson2019mimic,pollard_physionet_2026} and CheXpert~Plus \cite{Irvin2019,chexpertplus}, paired with their structured radiology reports from SRRG~\cite{Delbrouck2025}.
The combined cohort comprises 126,334 patients, partitioned at the patient level into training (125,438 patients), validation (473 patients), and test (423 patients) sets following the SRRG splits.
After restricting to frontal AP/PA views, the full training dataset contains 384,476 unique image--report pairs.
Concept labels corresponding to radiographic findings are extracted from the report impressions using the specialized SRR-BERT model~\cite{Delbrouck2025}.
We construct training subsets containing $\{1,~\frac{1}{2},~\frac{1}{4},~\frac{1}{8}, \ldots,~\frac{1}{1024}\}$ of the full training data, yielding dataset sizes from 384,476 down to 375 image--report pairs (100\% to approximately 0.1\%).
We fine-tune two generative models on each dataset size, one conditioned on report impressions and one on concept keywords, resulting in 22 training runs in total.
All runs start from the same pretrained Stable Diffusion checkpoint and share the same architecture, image resolution (512$\times$512), batch size (128), and optimizer settings (AdamW with weight decay $1\times 10^{-4}$).
A constant learning rate ($2 \times 10^{-4}$) allows successive checkpoints to be compared without introducing learning-rate annealing as training progresses.
Training durations are set within the available computational budget: the full-data run receives the largest total compute allocation, and smaller datasets receive more repeated training epochs.
Further dataset and implementation details are provided in Appendix~\ref{appendix:data}--\ref{appendix:implementation}.

\paragraph{Concept Exposure.}
Runs train without early stopping for a dataset-dependent number of epochs, ranging from 10--16 on the largest datasets to as many as 64 on the smallest, so total training compute differs across dataset sizes.
We save checkpoints at sub-epoch and multi-epoch intervals to characterize learning across dataset sizes and cumulative concept exposure.
Because architecture, resolution, and batch size are fixed, training compute is proportional to the total number of image presentations, $T = N \times E$, where $N$ is the number of image--report pairs in a dataset and $E$ is the training duration in epochs, including fractional epochs.
Checkpoints with equal $T$ thus share matched compute; $T$ does not, however, indicate how often each concept is seen, because concepts differ in prevalence.
We therefore estimate the concept exposure of each model checkpoint as $P_i = U_i \times E$, where $U_i$ is the number of unique training images labeled positive for concept $i$; repeated presentations of the same image are counted at every epoch.
Further discussion of these choices is provided in Appendix~\ref{appendix:budgets}.

\begin{figure}[htb]
\centering
\includegraphics[width=0.5\textwidth, trim=0 0 0 0]{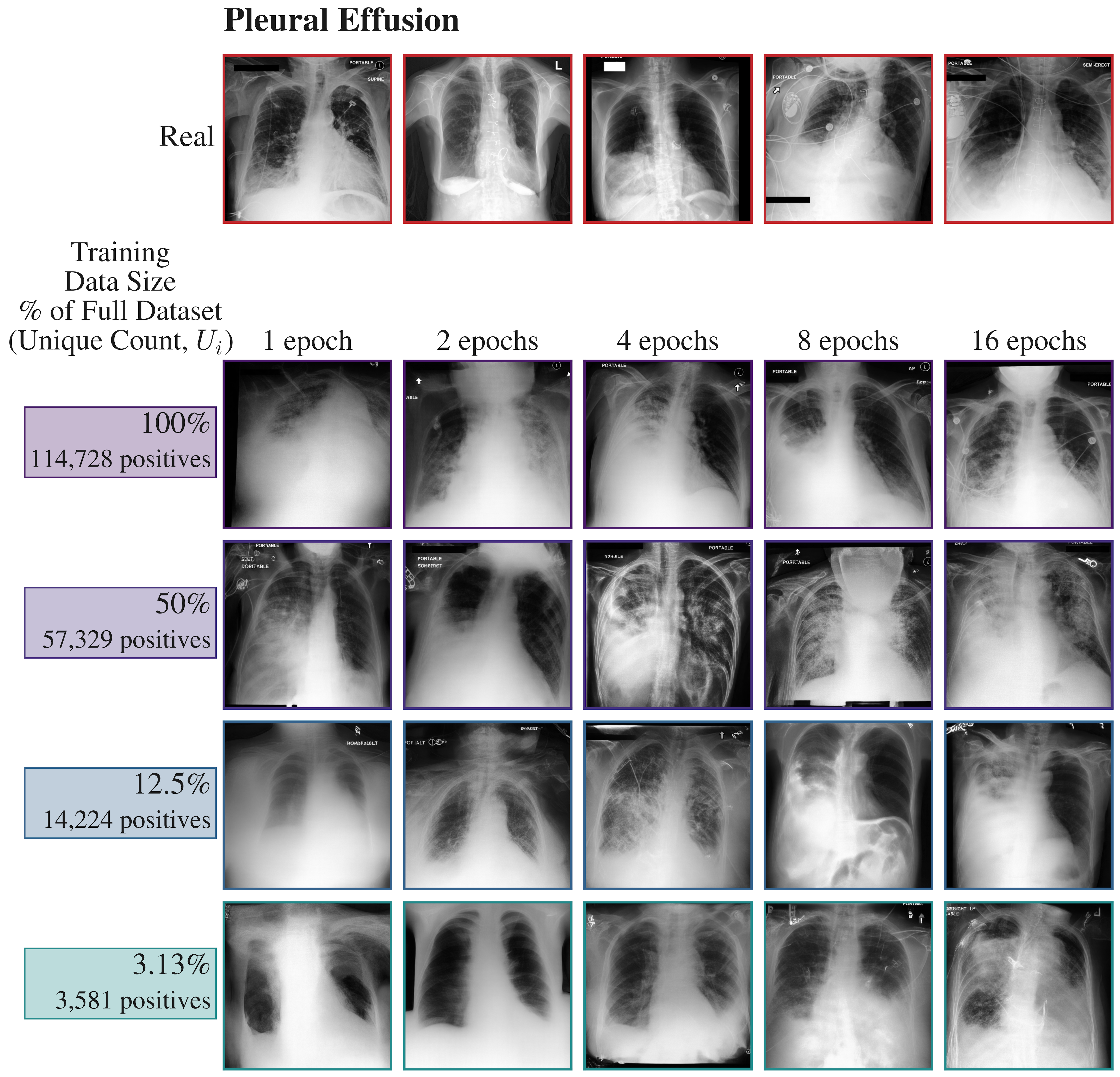}
\caption{Synthetic CXRs prompted for pleural effusion, across training dataset sizes (rows, color-coded) and training epochs (columns), with real examples in the top row.}
\label{fig:eyecandy}
\end{figure}

\paragraph{Synthetic Image Generation and Evaluation.}
At each checkpoint, we generate one synthetic radiograph for each of 556 held-out test reports, selected to balance positive examples across concepts.
Each model is prompted in the format it was trained on: the report impression, or its concept-keyword version.
Images are generated at $512 \times 512$ resolution using 10 sampling steps, guidance scale 3.0, and a new random seed per image.

We refer to how reliably synthetic images depict their prompted concepts as \textbf{diagnostic alignment}.
We assess it with a judge panel built entirely from real data in four steps (Fig.~\ref{fig:method}b).
First, three frozen medical vision encoders (RAD-DINO~\cite{perezRaddino}, MedSigLIP~\cite{Sellergren2026medgemma}, and Ark+~\cite{Ma2026ark}) embed real training images.
Second, we train one binary classification adapter per encoder and concept on these embeddings; each encoder--adapter pair is one judge.
Third, we convert each judge's predictions to percentile ranks, putting the three judges on a common scale, and average them into a per-concept panel score.
Fourth, we score held-out real validation images with the panel and compute per-concept AUROC against labels extracted from the validation report impressions.
We evaluate nine radiographic concepts, all with panel validation AUROC of at least 0.84: No~Finding, Atelectasis, Cardiomegaly, Edema, Emphysema, Pleural Effusion, Pneumonia, Pneumothorax, and Pulmonary Congestion.

At test time, the frozen judge panel scores every synthetic image (Fig.~\ref{fig:method}c).
Each synthetic image inherits the concept labels of the test-set report impression used as its prompt.
For each concept, we then compute AUROC against these labels; this AUROC serves as our measure of diagnostic alignment.
Applying the same procedure to the held-out real radiographs paired with these test impressions yields a real-image AUROC reference for each concept.
To assess distributional discrepancy, coverage, and diversity (Section~\ref{sec:coverage}) independently of the diagnostic judge panel, we use a separate frozen encoder, BioViL-T~\cite{biovilt}.
Judge panel details are provided in Appendix~\ref{appendix:judges}; distributional metrics and curve fitting are described alongside the corresponding results.

\section{Experiments and Results}

\subsection{Sigmoid Curves Characterize Concept Learning}
\label{sec:characterize}
\begin{figure}[htb]
\centering
\includegraphics[width=0.77\textwidth, trim=0 0 0 0]{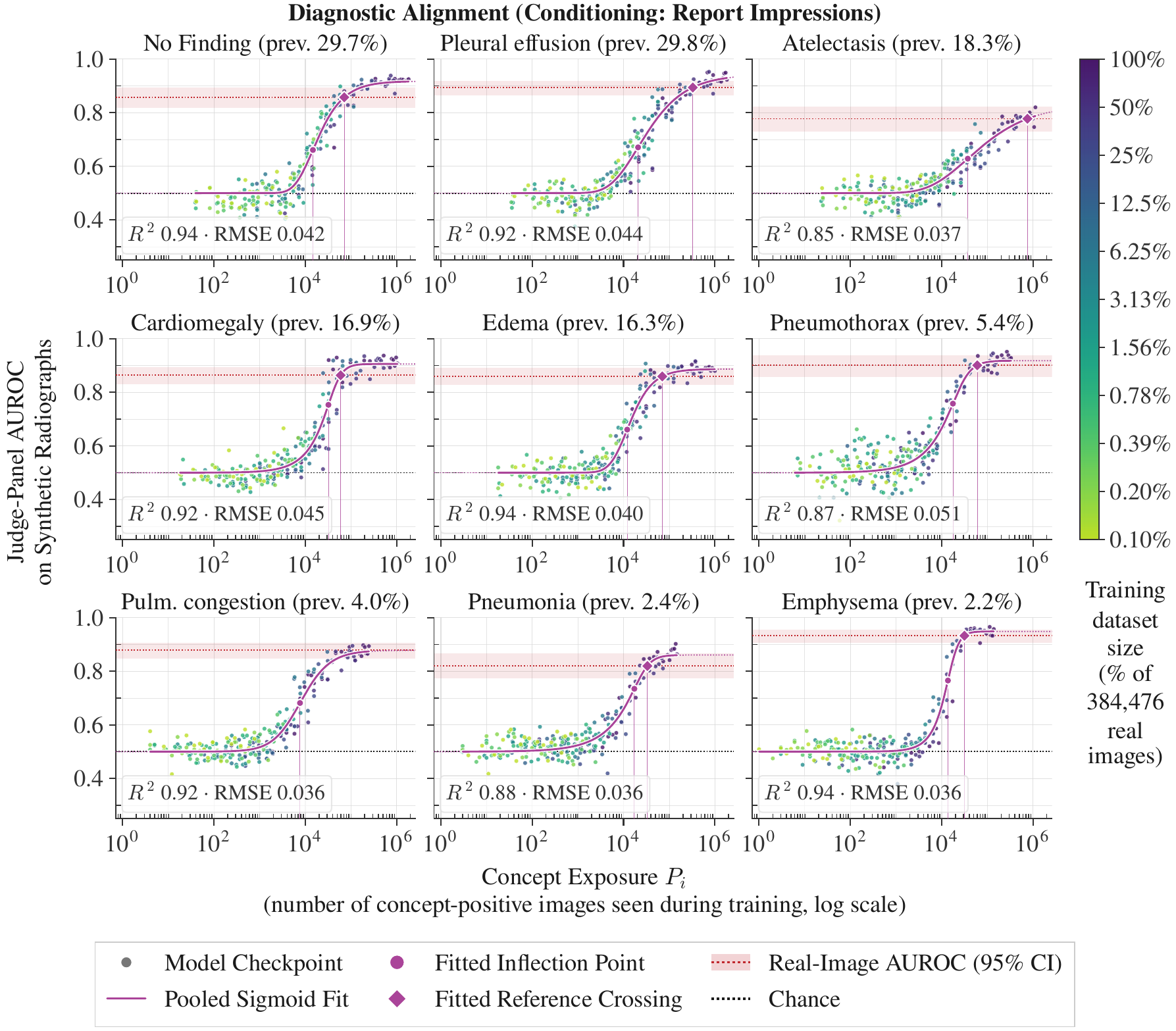}
\caption{Diagnostic alignment rises with concept exposure along concept-specific sigmoid curves. Each point is the judge-panel AUROC of one model checkpoint on 556 synthetic radiographs; color indicates training dataset size.}
\label{fig:diagnostic_learning}
\end{figure}

Figure~\ref{fig:eyecandy} illustrates how synthetic radiographs change across training dataset sizes and epochs.
To quantify how diagnostic alignment develops with training, we fit a generalized sigmoid curve for each concept, relating judge-panel AUROC to log-scale concept exposure, $\log_{10}(P_i)$ (Figure~\ref{fig:diagnostic_learning}).
Each fit pools checkpoints from all dataset sizes.
The fitted reference crossing marks where the curve reaches the concept's real-image AUROC.
The fitted inflection point marks the exposure at which improvement is steepest, indicating the order of magnitude of exposure at which each concept is learned most rapidly.
Mathematical details of the fitting procedure are provided in Appendix~\ref{appendix:richards}.

Across all nine concepts, sigmoid curves describe learning well, with an initial region near chance AUROC, rapid improvement, and diminishing gains at higher exposure ($R^2 = 0.85$--$0.94$, $\mathrm{RMSE} = 0.036$--$0.051$ AUROC units).
Fitted upper asymptotes range from 0.83 for atelectasis to 0.95 for emphysema (Table~\ref{tab:pooled_fits}).
Eight of nine concepts reach or surpass their real-image AUROC reference: six between 30,000 and 80,000 concept-positive presentations, and pleural effusion and atelectasis at approximately 330,000 and 750,000, respectively; pulmonary congestion's fitted plateau exceeds its reference by less than 0.001, placing its crossing far beyond the observed range.
Notably, the exposure a concept requires does not track its prevalence: the early reference crossings include three of the four least prevalent concepts (emphysema, pneumonia, and pneumothorax), whereas the high-prevalence pleural effusion and atelectasis cross last.
Concept-specific factors such as visual distinctiveness and label ambiguity may instead explain these differences (Appendix~\ref{appendix:c1}).

These pooled curves do not separate unique images from repeated presentations. At matched compute, however, larger datasets offer no consistent advantage over repeated passes through smaller ones within the tested budgets (Appendix~\ref{appendix:b4}). 

\subsection{Sigmoid Curves Predict Concept Learning}

\begin{figure}[htb]
\centering
\includegraphics[width=0.77\textwidth, trim=0 0 0 0]{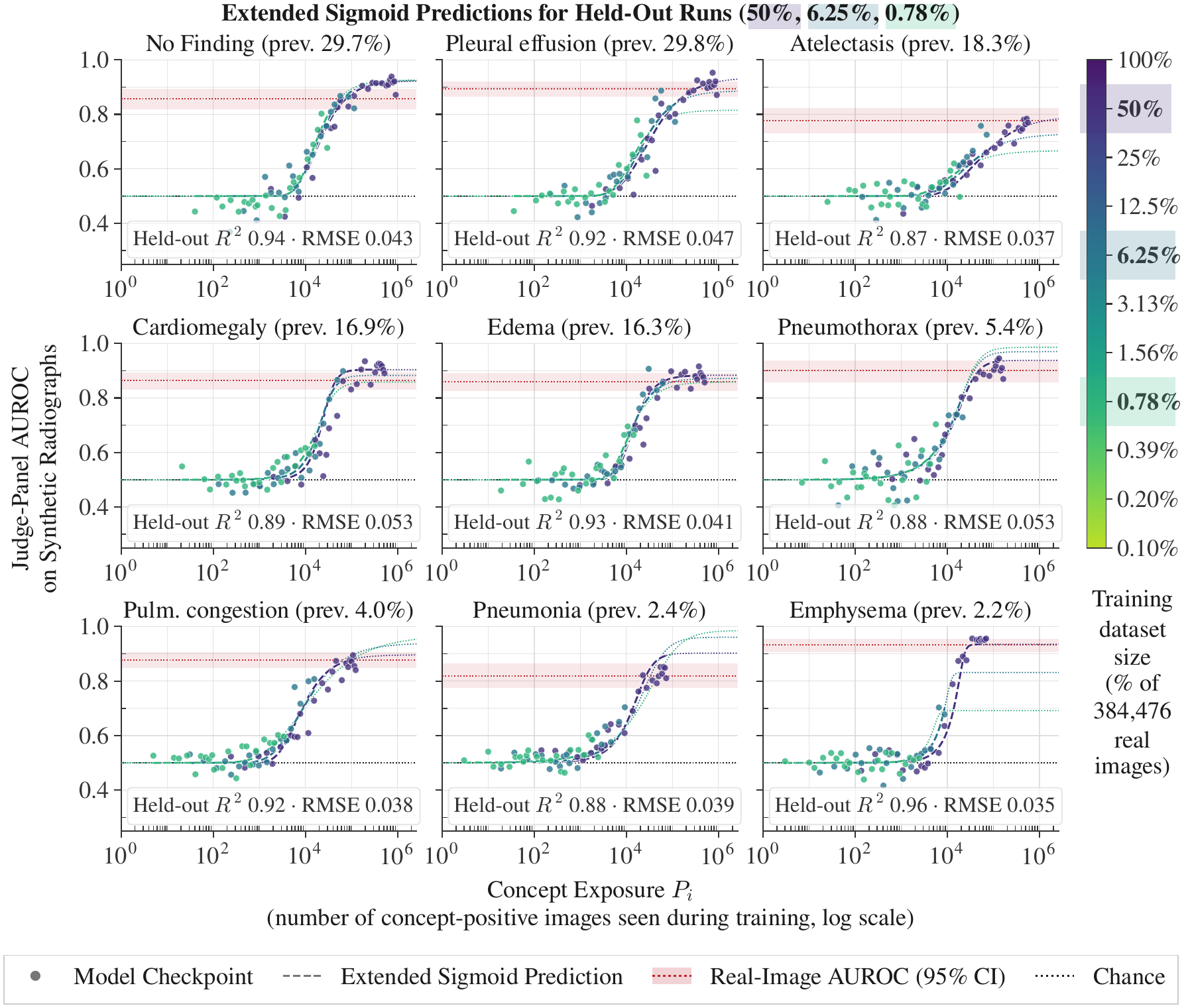}
\caption{Sigmoid curves fitted to eight training runs predict concept learning in three held-out runs. Points show checkpoints from the held-out runs; dashed lines show their predicted trajectories; insets report held-out $R^2$ and RMSE.}
\label{fig:prediction}
\end{figure}

The pooled curves in Section~\ref{sec:characterize} describe the runs they were fitted to.
To test whether these scaling laws can forecast new runs, we extend the sigmoid model so that its parameters depend on the number of unique concept-positive training images, yielding a family of curves indexed by dataset size (Appendix~\ref{appendix:extended}).
We fit this extended sigmoid model to checkpoints from eight training runs and hold out three runs entirely for evaluation (the 50\%, 6.25\%, and 0.78\% data runs).
In these runs, predicted trajectories closely match the held-out checkpoints for all nine concepts (Figure~\ref{fig:prediction}; held-out $R^2 = 0.87$--$0.96$, $\mathrm{RMSE} = 0.035$--$0.053$).
Mean held-out $R^2$ and RMSE (0.91 and 0.043) are close to the model's in-sample values on its eight fitting runs (0.91 and 0.040). Because the held-out dataset sizes lie within the range of the fitting runs, this test evaluates interpolation across dataset sizes rather than extrapolation beyond them. A single pooled curve fitted to the same eight runs, without dependence on dataset size, predicts the held-out runs equally well (held-out $R^2$ = 0.87–0.96): within the tested range, concept exposure alone carries the predictive information. 
Appendices~\ref{appendix:extended} and~\ref{appendix:b2} give the functional form and fitted parameters, so that practitioners can predict a concept's AUROC trajectory from its number of unique positive training images and the planned number of epochs.

\subsection{Simplified Text Conditioning Shifts Concept Learning to Lower Exposure}
\label{sec:prompts}
\begin{figure}[htb]
\centering
\includegraphics[width=0.77\textwidth, trim=0 0 0 0]{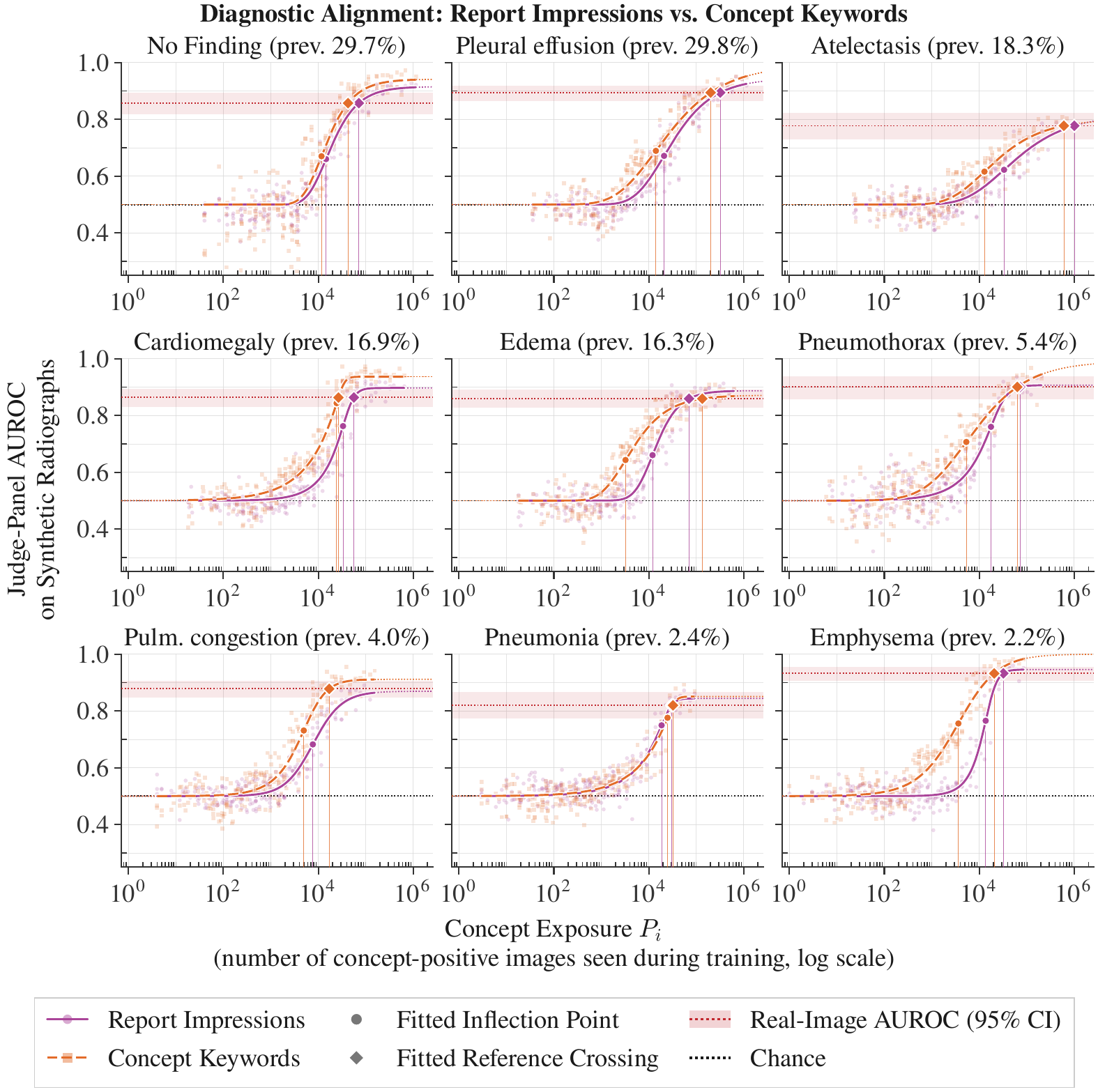}
\caption{Concept-keyword prompts (orange) yield lower fitted inflection exposures than report impressions (purple) for eight of nine concepts.}
\label{fig:conditioning_comparison}
\end{figure}

Report impressions contain verbose sentences that describe many aspects of a radiograph beyond the target concept (e.g., support devices, comparisons with prior studies, and negated findings).
We therefore explore a second, simplified prompt format based on concept keywords, such as ``Present: Cardiomegaly", which lists only the labels marked present or uncertain in each impression and omits negated findings and other descriptive text.
We train a second set of eleven runs with this format, one per dataset size, and evaluate their synthetic images, generated from the keyword version of the same test prompts, with the same judge panel.
We then fit separate sigmoid curves for each prompt format (Figure~\ref{fig:conditioning_comparison}).
We observe that keyword prompts shift the scaling curves themselves, moving the fitted inflection mark to lower exposure for eight of nine concepts, with the largest reductions for emphysema, edema, and pneumothorax.
Of the seven concepts that reach their real-image AUROC reference within the observed exposure range under both formats, five do so with less exposure under keyword prompts.
Prompt design thus offers a simple, practical lever for reducing the training each concept requires; Appendix~\ref{appendix:c4} discusses which aspects of the keyword format may drive this gain.

\subsection{High Diagnostic Alignment Does Not Imply Complete Coverage}
\label{sec:coverage}
\begin{figure}[htb]
\centering
\includegraphics[width=0.68\textwidth, trim=0 0 0 0]{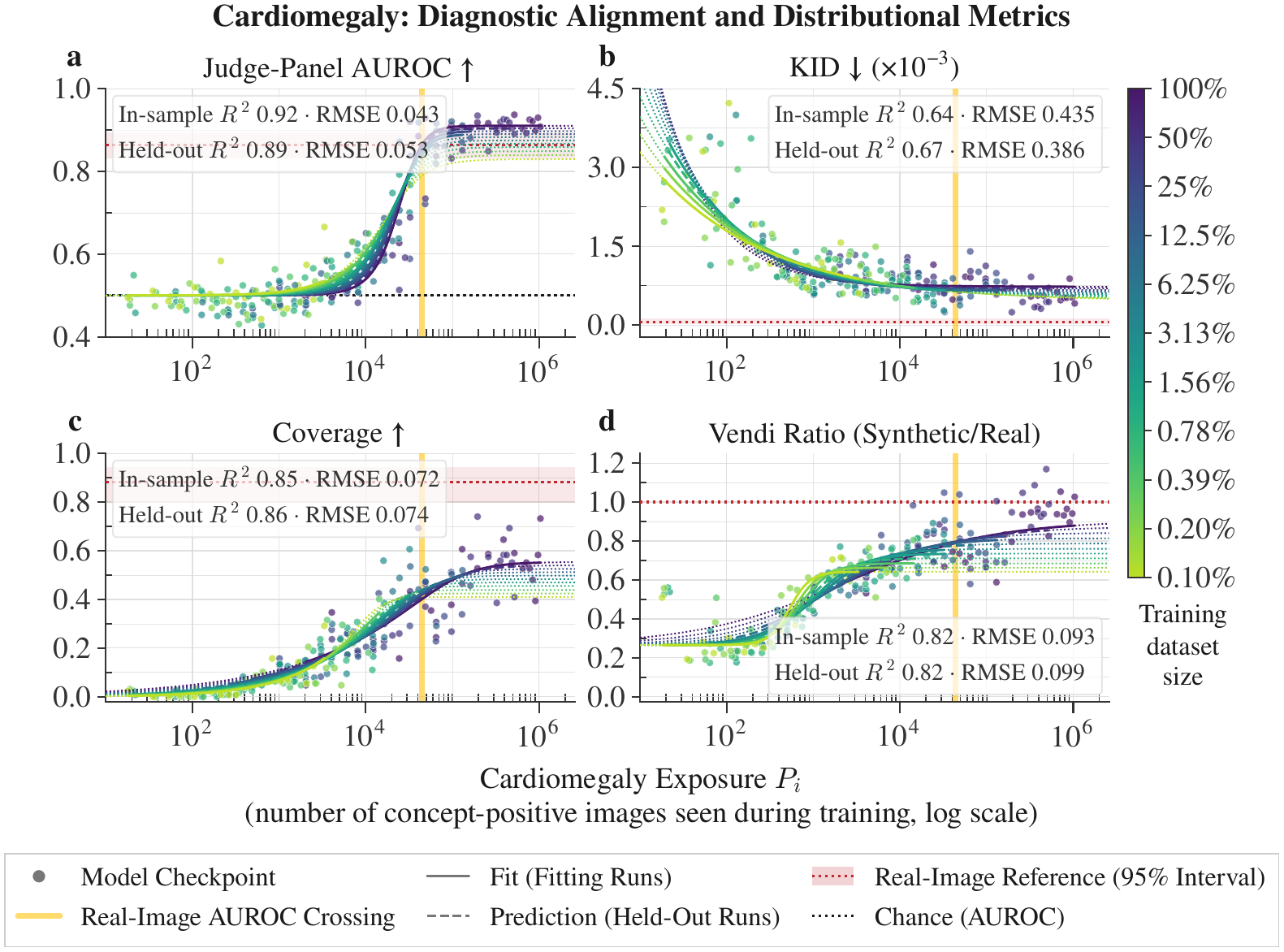}
\caption{Diagnostic alignment and distributional metrics for the cardiomegaly example: AUROC reaches its real-image reference while coverage plateaus well below it.}
\label{fig:distributional_cardiomegaly}
\end{figure}

Diagnostic AUROC, however, rewards recognizability alone: a generative model could score highly by producing near-identical, exaggerated depictions of each concept that are easy to classify but fail to reflect the variation of real radiographs.
Synthetic images must therefore also be compared with real radiographs as distributions, which we do in BioViL-T embedding space, separately for concept-positive and concept-negative prompts (Appendix~\ref{appendix:metrics}).
Kernel inception distance (KID)~\cite{kid2018} measures how far the synthetic distribution lies from the real one; coverage~\cite{naeem20a} is the fraction of real images whose nearest-neighbors contains at least one synthetic image; and the synthetic-to-real Vendi ratio~\cite{friedman2023the} compares the effective number of distinct images in each set, where 1.0 indicates equal diversity.

Figure~\ref{fig:distributional_cardiomegaly} shows these metrics for cardiomegaly-positive prompts.
KID drops sharply while AUROC is still near chance, suggesting that generic radiograph appearance is learned before the concept itself.
AUROC then reaches its real-image reference at approximately 60,000 concept-positive presentations, yet coverage plateaus near 0.55, well below the real reference of about 0.88, and KID remains above its reference at the largest exposures.
This gap does not reflect collapsed diversity: the Vendi ratio approaches 1.0, so synthetic images are about as varied as real ones but do not span the same regions of the real distribution.
These metrics are also predictable in held-out runs (held-out $R^2 = 0.67$--$0.86$; Appendix~\ref{appendix:b2}). The remaining concepts show the same coverage and KID gaps, with Vendi ratios spanning 0.85--1.29 (Appendix~\ref{appendix:distributional_metrics}).

\section{Discussion}
We extend empirical scaling laws from whole datasets to individual medical concepts by measuring training as concept exposure, which accounts for the uneven prevalence of concepts within medical images.
Diagnostic alignment rises with exposure along sigmoid curves that forecast held-out runs with high $R^2$ values.
The exposure a concept requires does not track its prevalence; instead, atelectasis and pneumonia, with only fair-to-moderate published inter-reader agreement ($\kappa = 0.37$--$0.53$; Appendix~\ref{appendix:c1}), reach the lowest AUROC plateaus.
Keyword prompts shift the curves toward lower exposure, possibly because they omit negated findings and reduce verbosity.
High diagnostic AUROC, however, measures discriminability by a classifier rather than clinical fidelity and does not guarantee coverage of real-image variation, which should be checked before synthetic images are used to augment real data.
These results come from one pretrained model, one training run per configuration, automatically extracted labels; we discuss these limitations, and possible explanations for concept-specific learning, in Appendix~\ref{appendix:discussion}.
Within these limits, concept-level scaling laws could offer a principled basis for allocating training resources in medical text-to-image generation.


\clearpage

\bibliography{midl27}

@article{RoentGenBluethgen2024,
  title = {A vision–language foundation model for the generation of realistic chest X-ray images},
  volume = {9},
  ISSN = {2157-846X},
  url = {http://dx.doi.org/10.1038/s41551-024-01246-y},
  DOI = {10.1038/s41551-024-01246-y},
  number = {4},
  journal = {Nature Biomedical Engineering},
  publisher = {Springer Science and Business Media LLC},
  author = {Bluethgen,  Christian and Chambon,  Pierre and Delbrouck,  Jean-Benoit and van der Sluijs,  Rogier and Połacin,  Małgorzata and Zambrano Chaves,  Juan Manuel and Abraham,  Tanishq Mathew and Purohit,  Shivanshu and Langlotz,  Curtis P. and Chaudhari,  Akshay S.},
  year = {2024},
  month = Aug,
  pages = {494–506}
}

@inproceedings{
esser2024scaling,
title={Scaling Rectified Flow Transformers for High-Resolution Image Synthesis},
author={Patrick Esser and Sumith Kulal and Andreas Blattmann and Rahim Entezari and Jonas M{\"u}ller and Harry Saini and Yam Levi and Dominik Lorenz and Axel Sauer and Frederic Boesel and Dustin Podell and Tim Dockhorn and Zion English and Robin Rombach},
booktitle={Forty-first International Conference on Machine Learning},
year={2024},
url={https://openreview.net/forum?id=FPnUhsQJ5B}
}

@article{Irvin2019,
  title = {CheXpert: A Large Chest Radiograph Dataset with Uncertainty Labels and Expert Comparison},
  volume = {33},
  ISSN = {2159-5399},
  url = {http://dx.doi.org/10.1609/aaai.v33i01.3301590},
  DOI = {10.1609/aaai.v33i01.3301590},
  number = {01},
  journal = {Proceedings of the AAAI Conference on Artificial Intelligence},
  publisher = {Association for the Advancement of Artificial Intelligence (AAAI)},
  author = {Irvin,  Jeremy and Rajpurkar,  Pranav and Ko,  Michael and Yu,  Yifan and Ciurea-Ilcus,  Silviana and Chute,  Chris and Marklund,  Henrik and Haghgoo,  Behzad and Ball,  Robyn and Shpanskaya,  Katie and Seekins,  Jayne and Mong,  David A. and Halabi,  Safwan S. and Sandberg,  Jesse K. and Jones,  Ricky and Larson,  David B. and Langlotz,  Curtis P. and Patel,  Bhavik N. and Lungren,  Matthew P. and Ng,  Andrew Y.},
  year = {2019},
  month = Jul,
  pages = {590–597}
}

@inproceedings{perez-garcia_bond-taylor_radedit,
    title        = {{RadEdit}: Stress-Testing Biomedical Vision Models via Diffusion Image Editing},
    author       = {P{\'e}rez-Garc{\'i}a, Fernando and Bond-Taylor, Sam and Sanchez, Pedro P. and van Breugel, Boris and Castro, Daniel C. and Sharma, Harshita and Salvatelli, Valentina and Wetscherek, Maria T. A. and Richardson, Hannah and Lungren, Matthew P. and Nori, Aditya and Alvarez-Valle, Javier and Oktay, Ozan and Ilse, Maximilian},
    year         = 2025,
    booktitle    = {Computer Vision -- ECCV 2024},
    publisher    = {Springer Nature Switzerland},
    address      = {Cham},
    pages        = {358--376},
    isbn         = {978-3-031-73254-6},
    editor       = {Leonardis, Ale{\v{s}} and Ricci, Elisa and Roth, Stefan and Russakovsky, Olga and Sattler, Torsten and Varol, G{\"u}l}
}

@inproceedings{Alhamoud2025,
  title = {Vision-Language Models Do Not Understand Negation},
  url = {http://dx.doi.org/10.1109/CVPR52734.2025.02757},
  DOI = {10.1109/cvpr52734.2025.02757},
  booktitle = {2025 IEEE/CVF Conference on Computer Vision and Pattern Recognition (CVPR)},
  publisher = {IEEE},
  author = {Alhamoud,  Kumail and Alshammari,  Shaden and Tian,  Yonglong and Li,  Guohao and Torr,  Philip H.S. and Kim,  Yoon and Ghassemi,  Marzyeh},
  year = {2025},
  month = Jun,
  pages = {29612–29622}
}

@misc{RoentGenV2Moroianu2025,
  doi = {10.48550/ARXIV.2508.16783},
  url = {https://arxiv.org/abs/2508.16783},
  author = {Moroianu,  Stefania L. and Bluethgen,  Christian and Chambon,  Pierre and Cherti,  Mehdi and Delbrouck,  Jean-Benoit and Paschali,  Magdalini and Price,  Brandon and Gichoya,  Judy and Jitsev,  Jenia and Langlotz,  Curtis P. and Chaudhari,  Akshay S.},
  title = {Improving Performance,  Robustness,  and Fairness of Radiographic AI Models with Finely-Controllable Synthetic Data},
  publisher = {arXiv},
  year = {2025},
  copyright = {arXiv.org perpetual,  non-exclusive license}
}

@article{Holste2024,
  title = {Towards long-tailed,  multi-label disease classification from chest X-ray: Overview of the CXR-LT challenge},
  volume = {97},
  ISSN = {1361-8415},
  url = {http://dx.doi.org/10.1016/j.media.2024.103224},
  DOI = {10.1016/j.media.2024.103224},
  journal = {Medical Image Analysis},
  publisher = {Elsevier BV},
  author = {Holste,  Gregory and Zhou,  Yiliang and Wang,  Song and Jaiswal,  Ajay and Lin,  Mingquan and Zhuge,  Sherry and Yang,  Yuzhe and Kim,  Dongkyun and Nguyen-Mau,  Trong-Hieu and Tran,  Minh-Triet and Jeong,  Jaehyup and Park,  Wongi and Ryu,  Jongbin and Hong,  Feng and Verma,  Arsh and Yamagishi,  Yosuke and Kim,  Changhyun and Seo,  Hyeryeong and Kang,  Myungjoo and Celi,  Leo Anthony and Lu,  Zhiyong and Summers,  Ronald M. and Shih,  George and Wang,  Zhangyang and Peng,  Yifan},
  year = {2024},
  month = Oct,
  pages = {103224}
}

@article{Ktena2024,
  title = {Generative models improve fairness of medical classifiers under distribution shifts},
  volume = {30},
  ISSN = {1546-170X},
  url = {http://dx.doi.org/10.1038/s41591-024-02838-6},
  DOI = {10.1038/s41591-024-02838-6},
  number = {4},
  journal = {Nature Medicine},
  publisher = {Springer Science and Business Media LLC},
  author = {Ktena,  Ira and Wiles,  Olivia and Albuquerque,  Isabela and Rebuffi,  Sylvestre-Alvise and Tanno,  Ryutaro and Roy,  Abhijit Guha and Azizi,  Shekoofeh and Belgrave,  Danielle and Kohli,  Pushmeet and Cemgil,  Taylan and Karthikesalingam,  Alan and Gowal,  Sven},
  year = {2024},
  month = Apr,
  pages = {1166–1173}
}

@article{Zamzmi2025,
  title = {Scorecard for synthetic medical data evaluation},
  volume = {4},
  ISSN = {2731-3395},
  url = {http://dx.doi.org/10.1038/s44172-025-00450-1},
  DOI = {10.1038/s44172-025-00450-1},
  number = {1},
  journal = {Communications Engineering},
  publisher = {Springer Science and Business Media LLC},
  author = {Zamzmi,  Ghada and Subbaswamy,  Adarsh and Sizikova,  Elena and Margerrison,  Edward and Delfino,  Jana G. and Badano,  Aldo},
  year = {2025},
  month = Jul 
}

@article{Chen2026,
  title = {Boosting foundation models for rare eye disease diagnosis via a multimodal text-to-image generative framework},
  volume = {9},
  ISSN = {2398-6352},
  url = {http://dx.doi.org/10.1038/s41746-026-02560-2},
  DOI = {10.1038/s41746-026-02560-2},
  number = {1},
  journal = {npj Digital Medicine},
  publisher = {Springer Science and Business Media LLC},
  author = {Chen,  Ruoyu and Zhang,  Weiyi and Liu,  Bowen and Wu,  Xinyuan and Chen,  Xiaolan and Xu,  Pusheng and Liu,  Shunming and He,  Mingguang and Shi,  Danli},
  year = {2026},
  month = Mar 
}

@article{Li2026,
  title = {FairGen: preference-aligned diffusion for demographically equitable medical image synthesis},
  volume = {9},
  ISSN = {2398-6352},
  url = {http://dx.doi.org/10.1038/s41746-026-02868-z},
  DOI = {10.1038/s41746-026-02868-z},
  number = {1},
  journal = {npj Digital Medicine},
  publisher = {Springer Science and Business Media LLC},
  author = {Li,  Zhimin and Zhang,  Ruichen and Tan,  Zhen and Aizenstein,  Howard J. and Hu,  Jingtong and Chen,  Tianlong},
  year = {2026},
  month = Jun 
}

@article{Khosravi2025,
  title = {Exploring the potential of generative artificial intelligence in medical image synthesis: opportunities,  challenges,  and future directions},
  volume = {7},
  ISSN = {2589-7500},
  url = {http://dx.doi.org/10.1016/j.landig.2025.100890},
  DOI = {10.1016/j.landig.2025.100890},
  number = {9},
  journal = {The Lancet Digital Health},
  publisher = {Elsevier BV},
  author = {Khosravi,  Bardia and Purkayastha,  Saptarshi and Erickson,  Bradley J and Trivedi,  Hari M and Gichoya,  Judy W},
  year = {2025},
  month = Sep,
  pages = {100890}
}

@inproceedings{Peebles2023,
  title = {Scalable Diffusion Models with Transformers},
  url = {http://dx.doi.org/10.1109/ICCV51070.2023.00387},
  DOI = {10.1109/iccv51070.2023.00387},
  booktitle = {2023 IEEE/CVF International Conference on Computer Vision (ICCV)},
  publisher = {IEEE},
  author = {Peebles,  William and Xie,  Saining},
  year = {2023},
  month = Oct,
  pages = {4172–4182}
}

@inproceedings{Li2024,
  title = {On the Scalability of Diffusion-based Text-to-Image Generation},
  url = {http://dx.doi.org/10.1109/CVPR52733.2024.00898},
  DOI = {10.1109/cvpr52733.2024.00898},
  booktitle = {2024 IEEE/CVF Conference on Computer Vision and Pattern Recognition (CVPR)},
  publisher = {IEEE},
  author = {Li,  Hao and Zou,  Yang and Wang,  Ying and Majumder,  Orchid and Xie,  Yusheng and Manmatha,  R. and Swaminathan,  Ashwin and Tu,  Zhuowen and Ermon,  Stefano and Soatto,  Stefano},
  year = {2024},
  month = Jun,
  pages = {9400–9409}
}

@inproceedings{
liang2026scaling,
title={Scaling Laws for Diffusion Transformers},
author={Zhengyang Liang and Hao He and Ceyuan Yang and Bo Dai},
booktitle={The Fourteenth International Conference on Learning Representations},
year={2026},
url={https://openreview.net/forum?id=T985gm4sDA}
}

@misc{Chickering2026,
  doi = {10.48550/ARXIV.2608.17286},
  url = {https://arxiv.org/abs/2608.17286},
  author = {Chickering,  Kyle and Lin,  Wei-An and Bhanded,  Swayam and Saunders,  Dan and Tripathi,  Akshat and Song,  Jiaming and Buch,  Shyamal and Yan,  Xinchen},
  title = {Abra: Scaling Diffusion Image Training},
  publisher = {arXiv},
  year = {2026},
  copyright = {Creative Commons Attribution 4.0 International}
}

@inproceedings{
udandarao2024no,
title={No ''Zero-Shot'' Without Exponential Data: Pretraining Concept Frequency Determines Multimodal Model Performance},
author={Vishaal Udandarao and Ameya Prabhu and Adhiraj Ghosh and Yash Sharma and Philip Torr and Adel Bibi and Samuel Albanie and Matthias Bethge},
booktitle={The Thirty-eighth Annual Conference on Neural Information Processing Systems},
year={2024},
url={https://openreview.net/forum?id=9VbGjXLzig}
}

@article{Samuel2024,
  title = {Generating Images of Rare Concepts Using Pre-trained Diffusion Models},
  volume = {38},
  ISSN = {2159-5399},
  url = {http://dx.doi.org/10.1609/aaai.v38i5.28270},
  DOI = {10.1609/aaai.v38i5.28270},
  number = {5},
  journal = {Proceedings of the AAAI Conference on Artificial Intelligence},
  publisher = {Association for the Advancement of Artificial Intelligence (AAAI)},
  author = {Samuel,  Dvir and Ben-Ari,  Rami and Raviv,  Simon and Darshan,  Nir and Chechik,  Gal},
  year = {2024},
  month = Mar,
  pages = {4695–4703}
}

@article{Muennighoff2026,
 author  = {Niklas Muennighoff and Alexander M. Rush and Boaz Barak and Teven Le Scao and Aleksandra Piktus and Nouamane Tazi and Sampo Pyysalo and Thomas Wolf and Colin Raffel},
  title   = {Scaling Data-Constrained Language Models},
  journal = {Journal of Machine Learning Research},
  year    = {2025},
  volume  = {26},
  number  = {53},
  pages   = {1--66},
  url     = {http://jmlr.org/papers/v26/24-1000.html}
}

@inproceedings{heusel2017gans,
  title={GANs Trained by a Two Time-Scale Update Rule Converge to a Local Nash Equilibrium},
  author={Heusel, Martin and Ramsauer, Hubert and Unterthiner, Thomas and Nessler, Bernhard and Hochreiter, Sepp},
  booktitle={Advances in Neural Information Processing Systems (NIPS)},
  pages={6626--6637},
  year={2017}
}

@inproceedings{Cronshaw2026,
  title = {CSEval: A Framework for Evaluating Clinical Semantics in Text-to-Image Generation},
  url = {http://dx.doi.org/10.1109/ISBI61048.2026.11516022},
  DOI = {10.1109/isbi61048.2026.11516022},
  booktitle = {2026 IEEE 23rd International Symposium on Biomedical Imaging (ISBI)},
  publisher = {IEEE},
  author = {Cronshaw,  Robert and Vilouras,  Konstantinos and Yan,  Junyu and Du,  Yuning and Chen,  Feng and McDonagh,  Steven and Tsaftaris,  Sotirios A.},
  year = {2026},
  month = Apr,
  pages = {1–5}
}

@InProceedings{naeem20a,
  title = 	 {Reliable Fidelity and Diversity Metrics for Generative Models},
  author =       {Naeem, Muhammad Ferjad and Oh, Seong Joon and Uh, Youngjung and Choi, Yunjey and Yoo, Jaejun},
  booktitle = 	 {Proceedings of the 37th International Conference on Machine Learning},
  pages = 	 {7176--7185},
  year = 	 {2020},
  editor = 	 {III, Hal Daumé and Singh, Aarti},
  volume = 	 {119},
  series = 	 {Proceedings of Machine Learning Research},
  month = 	 {13--18 Jul},
  publisher =    {PMLR},
  url = 	 {https://proceedings.mlr.press/v119/naeem20a.html}
}

@inproceedings{Delbrouck2025,
  title = {Automated Structured Radiology Report Generation},
  url = {http://dx.doi.org/10.18653/v1/2025.acl-long.1301},
  DOI = {10.18653/v1/2025.acl-long.1301},
  booktitle = {Proceedings of the 63rd Annual Meeting of the Association for Computational Linguistics (Volume 1: Long Papers)},
  publisher = {Association for Computational Linguistics},
  author = {Delbrouck,  Jean-Benoit and Xu,  Justin and Moll,  Johannes and Thomas,  Alois and Chen,  Zhihong and Ostmeier,  Sophie and Azhar,  Asfandyar and Li,  Kelvin Zhenghao and Johnston,  Andrew and Bluethgen,  Christian and Reis,  Eduardo Pontes and Muneer,  Mohamed S and Varma,  Maya and Langlotz,  Curtis},
  year = {2025},
  pages = {26813–26829}
}

@article{Johnson2019mimic,
  title = {MIMIC-CXR,  a de-identified publicly available database of chest radiographs with free-text reports},
  volume = {6},
  ISSN = {2052-4463},
  url = {http://dx.doi.org/10.1038/s41597-019-0322-0},
  DOI = {10.1038/s41597-019-0322-0},
  number = {1},
  journal = {Scientific Data},
  publisher = {Springer Science and Business Media LLC},
  author = {Johnson,  Alistair E. W. and Pollard,  Tom J. and Berkowitz,  Seth J. and Greenbaum,  Nathaniel R. and Lungren,  Matthew P. and Deng,  Chih-ying and Mark,  Roger G. and Horng,  Steven},
  year = {2019},
  month = Dec 
}

@misc{chexpertplus,
  doi = {10.71718/6NVZ-PM34},
  url = {https://aimi.stanford.edu/datasets/chexpert-plus},
  author = {Chambon,  Pierre and Delbrouck,  Jean-Benoit and Sounack,  Thomas and Huang,  Shih-Cheng and Chen,  Zhihong and Varma,  Maya and Truong,  Steven QH and Chuong,  Chu The and Langlotz,  Curtis P},
  title = {CheXpert Plus},
  publisher = {Center for Artificial Intelligence in Medicine and Imaging},
  year = {2024}
}

@inproceedings{
alabdulmohsin2022revisiting,
title={Revisiting Neural Scaling Laws in Language and Vision},
author={Ibrahim Alabdulmohsin and Behnam Neyshabur and Xiaohua Zhai},
booktitle={Advances in Neural Information Processing Systems},
editor={Alice H. Oh and Alekh Agarwal and Danielle Belgrave and Kyunghyun Cho},
year={2022},
url={https://openreview.net/forum?id=h3RYh6IBBS}
}

@article{perezRaddino,
 title = {Exploring scalable medical image encoders beyond text supervision},
 issn = {2522-5839},
 url = {https://doi.org/10.1038/s42256-024-00965-w},
 doi = {10.1038/s42256-024-00965-w},
 journal = {Nature Machine Intelligence},
 author = {P{\'e}rez-Garc{\'i}a, Fernando and Sharma, Harshita and Bond-Taylor, Sam and Bouzid, Kenza and Salvatelli, Valentina and Ilse, Maximilian and Bannur, Shruthi and Castro, Daniel C. and Schwaighofer, Anton and Lungren, Matthew P. and Wetscherek, Maria Teodora and Codella, Noel and Hyland, Stephanie L. and Alvarez-Valle, Javier and Oktay, Ozan},
 month = jan,
 year = {2025},
}

@article{Sellergren2026medgemma,
  title = {An open vision-language model for diverse medical applications},
  volume = {32},
  ISSN = {1546-170X},
  url = {http://dx.doi.org/10.1038/s41591-026-04626-w},
  DOI = {10.1038/s41591-026-04626-w},
  number = {10},
  journal = {Nature Medicine},
  publisher = {Springer Science and Business Media LLC},
  author = {Sellergren,  Andrew and Kazemzadeh,  Sahar and Mahvar,  Fereshteh and Kiraly,  Atilla and Traverse,  Madeleine and Kohlberger,  Timo and Gao,  Chufan and Jaroensri,  Ronnachai and Xu,  Shawn and Jamil,  Fayaz and Hughes,  Cían and Lau,  Charles and Chen,  Justin and Yatziv,  Liron and Chen,  Tiffany and Sterling,  Bram and Baby,  Stefanie Anna and Baby,  Susanna Maria and Lai,  Jeremy and Schmidgall,  Samuel and Yang,  Lu and Chen,  Kejia and Bjornsson,  Per and Reddy,  Shashir and Brush,  Ryan and Philbrick,  Kenneth and Sadjad,  Bashir and Asiedu,  Mercy and Mezerreg,  Ines and Hu,  Howard and Yang,  Howard and Tiwari,  Richa and Jansen,  Sunny and Singh,  Preeti and Kim,  Yubin and McDuff,  Daniel and Kozlowski,  Catherine and Sico,  Rachelle and Kamath,  Aishwarya and Ferret,  Johan and Pathak,  Shreya and Vieillard,  Nino and Merhej,  Ramona and Perrin,  Sarah and Matejovicova,  Tatiana and Ramé,  Alexandre and Riviere,  Morgane and Rouillard,  Louis and Mesnard,  Thomas and Cideron,  Geoffrey and Grill,  Jean-bastien and Ramos,  Sabela and Yvinec,  Edouard and Casbon,  Michelle and Buchatskaya,  Elena and Alayrac,  Jean-Baptiste and Lepikhin,  Dmitry and Feinberg,  Vlad and Borgeaud,  Sebastian and Andreev,  Alek and Hardin,  Cassidy and Dadashi,  Robert and Hussenot,  Léonard and Joulin,  Armand and Bachem,  Olivier and Farabet,  Clement and Barral,  Joelle and Warkentin,  Tris and Shlens,  Jonathon and Fleet,  David and Azizi,  Shekoofeh and Cotruta,  Victor and Sanseviero,  Omar and Martins,  Gus and Kirk,  Phoebe and Rao,  Anand and Matias,  Yossi and Chou,  Katherine and Hassidim,  Avinatan and Webster,  Dale and Shetty,  Shravya and Goel,  Kavi and Liu,  Yun and Kirmizibayrak,  Can and Steiner,  David F. and Pilgrim,  Rory and Golden,  Daniel and Yang,  Lin},
  year = {2026},
  month = Oct,
  pages = {3695–3704}
}

@article{Ma2026ark,
  title = {Ark+: Supervised training a single high-performance AI foundation model from many differently labeled datasets—no label consolidation required},
  volume = {108},
  ISSN = {1361-8415},
  url = {http://dx.doi.org/10.1016/j.media.2025.103828},
  DOI = {10.1016/j.media.2025.103828},
  journal = {Medical Image Analysis},
  publisher = {Elsevier BV},
  author = {Ma,  DongAo and Pang,  Jiaxuan and Senthil Velan,  Shivasakthi and Gotway,  Michael B. and Liang,  Jianming},
  year = {2026},
  month = Feb,
  pages = {103828}
}

@misc{biovilt,
  doi = {10.48550/ARXIV.2301.04558},
  url = {https://arxiv.org/abs/2301.04558},
  author = {Bannur, Shruthi and Hyland, Stephanie and Liu, Qianchu and Perez-Garcia, Fernando and Ilse, Maximilian and Castro, Daniel C and Boecking, Benedikt and Sharma, Harshita and Bouzid, Kenza and Thieme, Anja and Schwaighofer, Anton and Wetscherek, Maria and Lungren, Matthew P and Nori, Aditya and Alvarez-Valle, Javier and Oktay, Ozan},
  title = {Learning to Exploit Temporal Structure for Biomedical Vision–Language Processing},
  publisher = {arXiv},
  year = {2023},
}

@misc{kid2018,
  doi = {10.48550/ARXIV.1801.01401},
  url = {https://arxiv.org/abs/1801.01401},
  author = {Bińkowski,  Mikołaj and Sutherland,  Danica J. and Arbel,  Michael and Gretton,  Arthur},
  title = {Demystifying MMD GANs},
  publisher = {arXiv},
  year = {2018},
  copyright = {arXiv.org perpetual,  non-exclusive license}
}

@article{
friedman2023the,
title={The Vendi Score: A Diversity Evaluation Metric for Machine Learning},
author={Dan Friedman and Adji Bousso Dieng},
journal={Transactions on Machine Learning Research},
issn={2835-8856},
year={2023},
url={https://openreview.net/forum?id=g97OHbQyk1},
note={}
}

@article{RICHARDS1959,
  title = {A Flexible Growth Function for Empirical Use},
  volume = {10},
  ISSN = {1460-2431},
  url = {http://dx.doi.org/10.1093/jxb/10.2.290},
  DOI = {10.1093/jxb/10.2.290},
  number = {2},
  journal = {Journal of Experimental Botany},
  publisher = {Oxford University Press (OUP)},
  author = {Richards, F. J.},
  year = {1959},
  pages = {290–301}
}

@article{Miniati2008,
  title = {Value of chest radiography in phenotyping chronic obstructive pulmonary disease},
  volume = {31},
  ISSN = {1399-3003},
  url = {http://dx.doi.org/10.1183/09031936.00095607},
  DOI = {10.1183/09031936.00095607},
  number = {3},
  journal = {European Respiratory Journal},
  publisher = {European Respiratory Society (ERS)},
  author = {Miniati,  M. and Monti,  S. and Stolk,  J. and Mirarchi,  G. and Falaschi,  F. and Rabinovich,  R. and Canapini,  C. and Roca,  J. and Rabe,  K. F.},
  year = {2007},
  month = Dec,
  pages = {509–515}
}

@article{Albaum1996,
  title = {Interobserver Reliability of the Chest Radiograph in Community-Acquired Pneumonia},
  volume = {110},
  ISSN = {0012-3692},
  url = {http://dx.doi.org/10.1378/chest.110.2.343},
  DOI = {10.1378/chest.110.2.343},
  number = {2},
  journal = {Chest},
  publisher = {Elsevier BV},
  author = {Albaum,  Michael N. and Hill,  Lisa C. and Murphy,  Miles and Li,  Yi-Hwei and Fuhrman,  Carl R. and Britton,  Cynthia A. and Kapoor,  Wishwa N. and Fine,  Michael J.},
  year = {1996},
  month = Aug,
  pages = {343–350}
}

@misc{Hestness2017,
      title={Deep Learning Scaling is Predictable, Empirically}, 
      author={Joel Hestness and Sharan Narang and Newsha Ardalani and Gregory Diamos and Heewoo Jun and Hassan Kianinejad and Md. Mostofa Ali Patwary and Yang Yang and Yanqi Zhou},
      year={2017},
      eprint={1712.00409},
      archivePrefix={arXiv},
      primaryClass={cs.LG},
      url={https://arxiv.org/abs/1712.00409}, 
}

@misc{Kaplan2020,
      title={Scaling Laws for Neural Language Models}, 
      author={Jared Kaplan and Sam McCandlish and Tom Henighan and Tom B. Brown and Benjamin Chess and Rewon Child and Scott Gray and Alec Radford and Jeffrey Wu and Dario Amodei},
      year={2020},
      eprint={2001.08361},
      archivePrefix={arXiv},
      primaryClass={cs.LG},
      url={https://arxiv.org/abs/2001.08361}, 
}

@misc{Hoffmann2022,
      title={Training Compute-Optimal Large Language Models}, 
      author={Jordan Hoffmann and Sebastian Borgeaud and Arthur Mensch and Elena Buchatskaya and Trevor Cai and Eliza Rutherford and Diego de Las Casas and Lisa Anne Hendricks and Johannes Welbl and Aidan Clark and Tom Hennigan and Eric Noland and Katie Millican and George van den Driessche and Bogdan Damoc and Aurelia Guy and Simon Osindero and Karen Simonyan and Erich Elsen and Jack W. Rae and Oriol Vinyals and Laurent Sifre},
      year={2022},
      eprint={2203.15556},
      archivePrefix={arXiv},
      primaryClass={cs.CL},
      url={https://arxiv.org/abs/2203.15556}, 
}

@misc{Kim2025,
      title={Pre-training under infinite compute}, 
      author={Konwoo Kim and Suhas Kotha and Percy Liang and Tatsunori Hashimoto},
      year={2025},
      eprint={2509.14786},
      archivePrefix={arXiv},
      primaryClass={cs.LG},
      url={https://arxiv.org/abs/2509.14786}, 
}

@misc{Lovelace2026,
      title={Prescriptive Scaling Laws for Data Constrained Training}, 
      author={Justin Lovelace and Christian Belardi and Srivatsa Kundurthy and Shriya Sudhakar and Kilian Q. Weinberger},
      year={2026},
      eprint={2605.01640},
      archivePrefix={arXiv},
      primaryClass={cs.LG},
      url={https://arxiv.org/abs/2605.01640}, 
}

@article{Ball2006,
  title = {Are Occult Pneumothoraces Truly Occult or Simply Missed?},
  volume = {60},
  ISSN = {0022-5282},
  url = {http://dx.doi.org/10.1097/01.ta.0000202462.96207.18},
  DOI = {10.1097/01.ta.0000202462.96207.18},
  number = {2},
  journal = {The Journal of Trauma: Injury,  Infection,  and Critical Care},
  publisher = {Ovid Technologies (Wolters Kluwer Health)},
  author = {Ball,  Chad G. and Kirkpatrick,  Andrew W. and Fox,  Danial L. and Laupland,  Kevin B. and Louis,  Luck J. and Andrews,  Gordon D. and Dunlop,  M Patricia and Kortbeek,  John B. and Nicolaou,  Savvas},
  year = {2006},
  month = Feb,
  pages = {294–299}
}

@article{Chon2011,
  title = {Calculation of the Cardiothoracic Ratio from Portable Anteroposterior Chest Radiography},
  volume = {26},
  ISSN = {1598-6357},
  url = {http://dx.doi.org/10.3346/jkms.2011.26.11.1446},
  DOI = {10.3346/jkms.2011.26.11.1446},
  number = {11},
  journal = {Journal of Korean Medical Science},
  publisher = {Korean Academy of Medical Sciences},
  author = {Chon,  Sung Bin and Oh,  Won Sup and Cho,  Jun Hwi and Kim,  Sam Soo and Lee,  Seung-Joon},
  year = {2011},
  pages = {1446}
}

@article{Diagnostics2022,
  title = {Inter- and Intra-Observer Agreement When Using a Diagnostic Labeling Scheme for Annotating Findings on Chest X-rays—An Early Step in the Development of a Deep Learning-Based Decision Support System},
  volume = {12},
  ISSN = {2075-4418},
  url = {http://dx.doi.org/10.3390/diagnostics12123112},
  DOI = {10.3390/diagnostics12123112},
  number = {12},
  journal = {Diagnostics},
  publisher = {MDPI AG},
  author = {Li,  Dana and Pehrson,  Lea Marie and Tøttrup,  Lea and Fraccaro,  Marco and Bonnevie,  Rasmus and Thrane,  Jakob and Sørensen,  Peter Jagd and Rykkje,  Alexander and Andersen,  Tobias Thostrup and Steglich-Arnholm,  Henrik and Stærk,  Dorte Marianne Rohde and Borgwardt,  Lotte and Hansen,  Kristoffer Lindskov and Darkner,  Sune and Carlsen,  Jonathan Frederik and Nielsen,  Michael Bachmann},
  year = {2022},
  month = Dec,
  pages = {3112}
}

@article{Hopstaken2004,
  title = {Inter-observer variation in the interpretation of chest radiographs for pneumonia in community-acquired lower respiratory tract infections},
  volume = {59},
  ISSN = {0009-9260},
  url = {http://dx.doi.org/10.1016/j.crad.2004.01.011},
  DOI = {10.1016/j.crad.2004.01.011},
  number = {8},
  journal = {Clinical Radiology},
  publisher = {Elsevier BV},
  author = {Hopstaken,  R.M and Witbraad,  T and van Engelshoven,  J.M.A and Dinant,  G.J},
  year = {2004},
  month = Aug,
  pages = {743–752}
}

@article{Miger2024,
  title = {Computed Tomography or Chest X-Ray to Assess Pulmonary Congestion in Dyspnoeic Patients with Acute Heart Failure},
  volume = {11},
  ISSN = {2055-5822},
  url = {http://dx.doi.org/10.1002/ehf2.14688},
  DOI = {10.1002/ehf2.14688},
  number = {2},
  journal = {ESC Heart Failure},
  publisher = {Oxford University Press (OUP)},
  author = {Miger,  Kristina and Overgaard Olesen,  Anne Sophie and Grand,  Johannes and Fabricius-Bjerre,  Andreas and Sajadieh,  Ahmad and Høst,  Nis and Køber,  Nanna and Abild,  Annemette and Pedersen,  Lars and Lawaetz Schultz,  Hans Henrik and Torp-Pedersen,  Christian and Ploug Boesen,  Mikael and Thune,  Jens Jakob and Nielsen,  Olav W.},
  year = {2024},
  month = Jan,
  pages = {1163–1173}
}

@article{Woodring1984,
  title = {Recognition of pleural effusion on supine radiographs: how much fluid is required?},
  volume = {142},
  ISSN = {1546-3141},
  url = {http://dx.doi.org/10.2214/ajr.142.1.59},
  DOI = {10.2214/ajr.142.1.59},
  number = {1},
  journal = {American Journal of Roentgenology},
  publisher = {American Roentgen Ray Society},
  author = {Woodring,  JH},
  year = {1984},
  month = Jan,
  pages = {59–64}
}

@article{Ruskin1987,
  title = {Detection of pleural effusions on supine chest radiographs},
  volume = {148},
  ISSN = {1546-3141},
  url = {http://dx.doi.org/10.2214/ajr.148.4.681},
  DOI = {10.2214/ajr.148.4.681},
  number = {4},
  journal = {American Journal of Roentgenology},
  publisher = {American Roentgen Ray Society},
  author = {Ruskin,  JA and Gurney,  JW and Thorsen,  MK and Goodman,  LR},
  year = {1987},
  month = Apr,
  pages = {681–683}
}

@article{pollard_physionet_2026, title = {{PhysioNet} as a global platform for biomedical research}, volume = {1}, issn = {3005-0693}, url = {https://doi.org/10.1038/s44360-026-00096-z}, doi = {10.1038/s44360-026-00096-z}, number = {8}, journal = {Nature Health}, author = {Pollard, Tom and Moody, Benjamin E. and Lehman, Li-wei H. and Gow, Brian J. and Fernandes, Chrystinne and Xie, Chen and Johnson, Alistair and Mark, Roger G. and Heldt, Thomas}, month = aug, year = {2026}, pages = {792--795},}

\clearpage
\appendix
\counterwithin{figure}{section}
\counterwithin{table}{section}

\startcontents[appendix]
\section*{Appendix contents}
\printcontents[appendix]{}{1}{\setcounter{tocdepth}{2}}
\bigskip

\clearpage
\section{Extended Methods}
\label{appendix:methods}

\subsection{Datasets}
\label{appendix:data}

\paragraph{Training cohort.}
We combine radiographs from MIMIC-CXR~\citep{Johnson2019mimic,pollard_physionet_2026} and CheXpert Plus~\citep{Irvin2019,chexpertplus} with their structured reports
from SRRG~\citep{Delbrouck2025}, following the SRRG patient-level partitions. The combined cohort contains
126,334 patients: 125,438 in training, 473 in validation, and 423 in testing. No
patient appears in more than one split. Restricting the training data to frontal
anteroposterior (AP) and posteroanterior (PA) views yields 384,476 distinct
image–report pairs. To construct the training subsets, we randomly shuffle the full
training set once and select the first $N$ pairs for each of eleven target fractions,
$\{1, \frac{1}{2}, \frac{1}{4}, \ldots, \frac{1}{1024}\}$, giving nested subsets of
384,476 down to 375 pairs within the patient-disjoint training partition.

\paragraph{Concept labels.}
We obtain concept labels by applying the publicly released SRR-BERT classifier
\citep{Delbrouck2025} (\texttt{StanfordAIMI/SRR-BERT-Leaves-with-Statuses}, leaf level)
to the structured impression of each report, without further training. SRR-BERT
assigns each impression sentence a set of leaf labels, each with a status (present,
uncertain, or absent); per impression we keep the strongest status across sentences
(present $>$ uncertain $>$ absent), and labels that are never mentioned are absent.
We treat only present as positive, and count uncertain and absent as negative. The
same binary labels are used to count concept-positive training images ($U_i$,
Table~\ref{tab:unique_positives}) and concept exposure ($P_i$), to train and select
the judge-panel adapters (Appendix~\ref{appendix:judges}), and to compute AUROC on
validation, synthetic, and real evaluation images. 
We define ``No Finding" as positive when none of the other 54 leaf labels, including
support devices such as lines, tubes, and pacemakers, has status present; an
impression with uncertain but no present labels therefore counts as No Finding
(31\% of No Finding training images). No subset contains zero positives for any
concept; the smallest count is 4 (emphysema, 0.10\% data subset).

\begin{sidewaystable}
\centering
\caption{Number of unique concept-positive training images $U_i$ per concept and
training dataset size. Each smaller dataset is a nested subset of the next larger one,
and counts are identical for both conditioning formats, which share the same images.
Uncertain mentions are counted as negative. No Finding is listed first; the remaining
concepts are ordered by prevalence in the full dataset.}
\label{tab:unique_positives}
\begin{tabular}{l rrrrrrrrrrr}
\toprule
 & \multicolumn{11}{c}{Training dataset size (\% of full dataset)} \\
\cmidrule(lr){2-12}
Concept & 100\% & 50\% & 25\% & 12.5\% & 6.25\% & 3.13\% & 1.56\% & 0.78\% & 0.39\% & 0.20\% & 0.10\% \\
\midrule
\textit{All images} & 384,476 & 192,238 & 96,119 & 48,060 & 24,030 & 12,015 & 6,007 & 3,004 & 1,502 & 751 & 375 \\
\midrule
No Finding           & 114,172 & 57,096 & 28,551 & 14,204 & 7,152 & 3,605 & 1,821 & 929 & 479 & 237 & 119 \\
Pleural effusion     & 114,728 & 57,329 & 28,636 & 14,224 & 7,103 & 3,581 & 1,767 & 855 & 406 & 221 & 120 \\
Atelectasis          & 70,365  & 35,233 & 17,594 & 8,837  & 4,457 & 2,213 & 1,092 & 581 & 296 & 148 & 71 \\
Cardiomegaly         & 64,987  & 32,589 & 16,180 & 8,181  & 4,102 & 2,008 & 1,019 & 498 & 224 & 109 & 52 \\
Edema                & 62,584  & 31,243 & 15,733 & 7,813  & 3,814 & 1,927 & 925   & 447 & 213 & 108 & 63 \\
Pneumothorax         & 20,574  & 10,210 & 5,205  & 2,683  & 1,338 & 650   & 322   & 176 & 90  & 46  & 19 \\
Pulmonary congestion & 15,449  & 7,714  & 3,887  & 1,900  & 973   & 491   & 229   & 106 & 51  & 24  & 12 \\
Pneumonia            & 9,260   & 4,570  & 2,241  & 1,135  & 579   & 296   & 155   & 76  & 38  & 20  & 11 \\
Emphysema            & 8,630   & 4,326  & 2,154  & 1,078  & 545   & 273   & 146   & 77  & 37  & 11  & 4 \\
\bottomrule
\end{tabular}
\end{sidewaystable}

\paragraph{Conditioning prompts.}
Both formats begin with the image view (e.g., ``AP view.''). Impression-conditioned
runs then use the structured impression text as written. Keyword-conditioned runs list,
in a fixed label order, the labels with status present and, in a separate section,
those with status uncertain, drawn from all 55 SRR-BERT leaf labels (including support
devices); absent labels are omitted. Because No Finding is positive whenever no other
label is present, every prompt contains at least one present label. For example, an
impression reporting pulmonary edema, bibasilar atelectasis, small bilateral
effusions, and possible pneumonia becomes ``AP view. Present: Edema, Atelectasis,
Simple pleural effusion. Uncertain: Pneumonia.'', and one with only uncertain labels
becomes ``AP view. Present: No Finding. Uncertain: Pneumonia.''

\paragraph{Label--prompt concordance.}
Because labels are extracted from the impression that serves as the prompt, and
keyword prompts are generated deterministically from these labels, every concept
labeled positive is stated as present in its keyword prompt and, according to
SRR-BERT, in its impression. Concepts stated as uncertain are counted as negative;
among the 556 evaluation prompts this affects at most 35 prompts (6\%) per concept,
except pneumonia with 86 (15\%) (Table~\ref{tab:eval_cohort}), and the same rule
scores the real-image reference. Remaining discordance reflects SRR-BERT extraction
errors: on 1,609 radiologist-reviewed test sentences, the classifier reaches a
micro-averaged F1 of 0.80~\citep{Delbrouck2025}.

\begin{table}[t]
\centering
\caption{Evaluation cohort composition: SRR-BERT status of each concept across the
556 evaluation images. Only present counts as positive; uncertain and
absent (including not mentioned) are both scored as negative, identically for
synthetic images and the real-image reference. Sampling keeps all available positives
for pneumonia and pneumothorax and targets 100 positives for the other concepts;
co-occurrence raises pleural effusion and cardiomegaly above this target, so counts
are not prevalences. No Finding has no uncertain status.}
\label{tab:eval_cohort}
\begin{tabular}{l r rr r}
\toprule
 & Positive & \multicolumn{2}{c}{Scored negative} & Patients \\
\cmidrule(lr){3-4}
Concept & (present) & Uncertain & Absent & (positive) \\
\midrule
No Finding           & 100 & 0  & 456 & 70 \\
\midrule
Pleural effusion     & 151 & 32 & 373 & 75 \\
Atelectasis          & 100 & 35 & 421 & 70 \\
Cardiomegaly         & 127 & 10 & 419 & 74 \\
Edema                & 100 & 10 & 446 & 54 \\
Pneumothorax         & 43  & 4  & 509 & 28 \\
Pulmonary congestion & 100 & 9  & 447 & 61 \\
Pneumonia            & 91  & 86 & 379 & 50 \\
Emphysema            & 100 & 1  & 455 & 40 \\
\bottomrule
\end{tabular}
\end{table}

\paragraph{Evaluation cohort.}
All evaluation uses 556 images drawn from the SRRG impression test split, in which every frontal image of a test
report is a separate case carrying its report's labels (2,288 candidates). Sampling
(seed 0) draws 100 ``No Finding" images at random, keeps all positives for pneumonia,
pneumothorax, and adds random positives
for the remaining concepts until each reaches 100, counting positives already drawn
for other concepts; co-occurrence leaves pleural effusion and cardiomegaly above this
target (151 and 127). The test labels keep SRR-BERT's own ``No Finding" output, which is
negative whenever any other label is present or uncertain, so test images without a
present label cannot be drawn; on the drawn images this definition agrees with the
training rule, and no evaluation ``No Finding" image has an uncertain label. The cohort
comprises 531 MIMIC-CXR and 25 CheXpert Plus images from 214 patients (median two
images per patient; Table~\ref{tab:eval_cohort}). Each case pairs a real image with
its own report: the impression, or the keyword prompt derived from its labels,
conditions generation, and the real image serves as the reference.
\subsection{Implementation Details}
\label{appendix:implementation}

Table~\ref{tab:hyperparams} lists all training and generation settings. Settings
were adapted from the Diffusers SD3 DreamBooth training script and are identical for
every dataset size and both conditioning formats.

\begin{table}[htbp]
\centering
\caption{Training and generation settings, shared by all runs.}
\label{tab:hyperparams}
\begin{tabular}{l p{0.62\textwidth}}
\toprule
Setting & Value \\
\midrule
\multicolumn{2}{l}{\textit{Training}} \\
Base model & \texttt{stabilityai/stable-diffusion-3.5-medium} \\
Trained parameters & All MMDiT parameters (full fine-tuning, no LoRA); VAE, CLIP-L,
  CLIP-G, and T5 frozen \\
Input & RGB (grayscale replicated to three channels); shorter side resized to 512
  (bilinear), center crop to $512\times512$, scaled to $[-1,1]$ \\
Augmentation & None \\
Timestep sampling & Logit-normal ($\mu=0$, $\sigma=1$) \\
Loss & MSE on the predicted clean latent (output preconditioning); uniform weighting \\
Caption dropout & None \\
Text length & CLIP encoders 77 tokens; T5 256 tokens \\
Optimizer & AdamW, $\beta=(0.9, 0.999)$, $\epsilon=10^{-8}$, weight decay $10^{-4}$ \\
Learning rate & $2\times10^{-4}$, constant, no warmup \\
Gradient clipping & Maximum norm 2.5 \\
Batch size & 128 (8 per GPU $\times$ 16 GPUs) \\
Precision & bf16 mixed precision \\
EMA & None \\
Data order & Sample shuffle buffer of 2{,}000; seed 0 \\
\midrule
\multicolumn{2}{l}{\textit{Generation}} \\
Sampler & Flow-matching Euler (\texttt{FlowMatchEulerDiscreteScheduler}), 10 steps \\
Guidance & Classifier-free, scale 3.0; empty unconditional prompt \\
Output & $512\times512$, bf16 \\
Seeds & Random base seed per generation run, image $j$ using base $+\,j$; not paired
  across checkpoints or conditioning formats \\
\bottomrule
\end{tabular}
\end{table}

\paragraph{Images.}
CheXpert Plus images were resized to a shorter side of 512 pixels (Lanczos) and
re-encoded as JPEG (quality 90) when the training shards were built; MIMIC-CXR images
were stored as provided in the MIMIC-CXR-JPG PhysioNet release.

\paragraph{Text encoding.}
The two CLIP encoders have a fixed 77-token context, whereas T5 receives up to 256
tokens. The median impression exceeds 77 CLIP tokens, so at least half of impressions
are truncated in the CLIP branch; none of 20,000 sampled keyword training prompts
exceeds this limit. The two conditioning formats therefore also differ in how much of
the prompt the CLIP encoders receive (Appendix~\ref{appendix:c4}).

\paragraph{Learning rate.}
The constant learning rate lets intermediate checkpoints represent different training
budgets along a common optimization trajectory, following constant-rate practice in
DiT \citep{Peebles2023} and the intermediate-checkpoint scaling analysis of Abra
\citep{Chickering2026}; weight decay is included because regularization affects
overfitting when data are repeated \citep{Kim2025}.

\paragraph{Checkpoint schedule.}
Checkpoints are saved at ten fractions of the first epoch ($1/32$, $1/16$, $1/8$,
$3/16$, $1/4$, $3/8$, $1/2$, $5/8$, $3/4$, and $7/8$); at 1, 1.5, 2, 3, 4, 5, 6, 8,
12, 16, 20, 24, 32, 40, 48, and 64 epochs, up to each run's maximum; and at the final
step. For the four smallest datasets, fractions that fall on the same optimizer step
are merged. Runs train for at most 10 epochs on the 100\%, 50\%, and 25\% datasets,
16 on the 12.5--3.13\% datasets, 32 on the 1.56\% and 0.78\% datasets, and 64 on the
0.39--0.10\% datasets. The impression-conditioned 100\% and 50\% runs were later
extended to 16 epochs, with a checkpoint at each integer epoch from 11 to 16. These
12 checkpoints have no keyword-conditioned counterpart, so the two formats have 237
and 225 checkpoints, respectively (Appendix~\ref{appendix:b3}).

\paragraph{Qualitative examples.}
Figure~\ref{fig:eyecandy} shows impression-conditioned runs for pleural effusion at the
checkpoints closest to 1, 2, 4, 8, and 16 epochs. Each cell shows an image from a
pleural effusion-positive prompt that the RAD-DINO judge classifies as positive at its
validation threshold (Appendix~\ref{appendix:judges}), taken in fixed order; the
authors chose the displayed set from eight non-overlapping draws, and the real-image
row follows the same rule. The examples therefore show judge-confirmed depictions
rather than random samples.
\subsection{Training Budgets and Concept Exposure}
\label{appendix:budgets}

\paragraph{Budgets.}
Table~\ref{tab:budgets} lists each run's maximum training duration and the
corresponding number of image presentations. Training both sets of runs required
approximately 700 GPU-hours, and generation, embedding extraction, and evaluation a
further 300, for approximately 1,000 GPU-hours on NVIDIA GH200 GPUs.

\begin{table}[htbp]
\centering
\caption{Training budget per run. $E_{\max}$: maximum training duration in epochs;
$T_{\max} = N \times E_{\max}$: total image presentations at that point. Where two
values are given, they are for impression- and keyword-conditioned runs,
respectively; the impression-conditioned 100\% and 50\% runs were extended from 10 to
16 epochs.}
\label{tab:budgets}
\begin{tabular}{r r r r}
\toprule
Dataset size & $N$ & $E_{\max}$ & $T_{\max}$ \\
\midrule
100\%  & 384,476 & 16 / 10 & 6,151,616 / 3,844,760 \\
50\%   & 192,238 & 16 / 10 & 3,075,808 / 1,922,380 \\
25\%   & 96,119  & 10      & 961,190 \\
12.5\% & 48,060  & 16      & 768,960 \\
6.25\% & 24,030  & 16      & 384,480 \\
3.13\% & 12,015  & 16      & 192,240 \\
1.56\% & 6,007   & 32      & 192,224 \\
0.78\% & 3,004   & 32      & 96,128 \\
0.39\% & 1,502   & 64      & 96,128 \\
0.20\% & 751     & 64      & 48,064 \\
0.10\% & 375     & 64      & 24,000 \\
\bottomrule
\end{tabular}
\end{table}

\paragraph{Concept exposure.}
For a dataset of $N$ image--report pairs, let $E$ be a checkpoint's training duration
in epochs and $U_i$ the number of unique training images positive for concept $i$
(Table~\ref{tab:unique_positives}). The total number of image presentations $T$ and
the concept exposure $P_i$ are related by
\begin{equation}
\label{eq:eq1}
    T = N \times E,\qquad P_i = U_i \times E = \frac{U_i}{N}\,T.
\end{equation}
$P_i$ counts repeated presentations and assumes that concept-positive images are
spread uniformly through each epoch, which the 2,000-sample shuffle buffer
approximates; at fractional epochs it is therefore an expected rather than an exact
count. With model, resolution, and batch size fixed, $T$ is a proxy for training
compute; because $P_i$ also depends on prevalence, equal concept exposure does not
imply equal compute (Appendix~\ref{appendix:b4}). Counting repeated presentations as
exposure follows evidence that reused examples behave similarly to fresh ones until
downstream performance peaks \citep{alabdulmohsin2022revisiting}.
\subsection{Diagnostic Judge Panel}
\label{appendix:judges}

\paragraph{Encoders.}
The judge panel uses three frozen medical image encoders, RAD-DINO
\citep{perezRaddino}, MedSigLIP \citep{Sellergren2026medgemma}, and Ark+
\citep{Ma2026ark} (Table~\ref{tab:encoders}). Each judge is one encoder followed by
small trained adapters, one per concept.

\begin{table}[htbp]
\centering
\caption{Judge encoders and adapter settings.}
\label{tab:encoders}
\begin{tabular}{l p{0.20\textwidth} p{0.22\textwidth} p{0.24\textwidth}}
\toprule
 & RAD-DINO & MedSigLIP & Ark+ \\
\midrule
Weights & \texttt{microsoft/\allowbreak rad-dino} & \texttt{google/\allowbreak medsiglip-448} &
  Swin-Large teacher (\texttt{Ark6\_\allowbreak swinLarge768\_\allowbreak ep50}) \\
Input & 512 center crop; model processor (518) & 512 center crop; model processor
  (448) & RGB, bicubic resize to $768\times768$; ImageNet normalization \\
Embedding & CLS token (768-d) & Pooled output (1152-d) & Pooled final stage
  (1536-d) \\
Adapter hidden size & 256 & 256 & 128 \\
Learning rate & $3\times10^{-4}$ & $3\times10^{-4}$ & $10^{-3}$ \\
Epochs & 3 & 8 & 3 \\
\bottomrule
\end{tabular}
\end{table}

\paragraph{Adapters.}
We train one binary adapter per encoder and SRR-BERT leaf label on embeddings of all
384,476 training images and use the adapters for the nine evaluated concepts. Each
adapter is a two-layer MLP (LayerNorm, linear, GELU, dropout 0.3, linear) trained with
binary cross-entropy weighted by the negative-to-positive ratio, AdamW (weight decay
$10^{-4}$, batch size 512), and a cosine schedule over 20 epochs, stopped at the
selected epoch. Hidden size, learning rate, and epoch count were selected per encoder
by average precision on a patient-grouped 12.5\% hold-out of the training split
(Table~\ref{tab:encoders}). Validation and test images are never used for adapter
training.

\paragraph{Validation set and calibration.}
Validation images are used only for calibration, thresholds, and validation AUROC:
the 1,620 frontal images of the SRRG validation split (all MIMIC-CXR), labeled with
the training rule, including the derived No Finding definition (570 positives). For
each judge and concept, we fit Platt scaling to the validation logits and record the
threshold that maximizes the Matthews correlation coefficient. Because the panel
operates on ranks, calibration and thresholds affect only the qualitative examples in
Figure~\ref{fig:eyecandy}.

\paragraph{Concept set.} We retained concepts whose panel validation AUROC exceeded 0.85 with an earlier version of the judge adapters. With the final adapters, panel validation AUROC for the nine evaluated concepts ranges from 0.84 (atelectasis) to 0.95 (pneumothorax;
Table~\ref{tab:judge_auroc}).

\paragraph{Panel score and AUROC.}
Each judge scores every image with its nine concept adapters. Within each evaluation
set, that is, the 556 images of one generation run or the 556 real images, we convert
each judge's logits to percentile ranks separately for each concept (average rank
for ties, divided by the set size) and average the three judges' ranks to obtain the
panel score. Concept-wise AUROC is computed from panel scores against the labels of
each image's source case, with uncertain labels counted as negative
(Appendix~\ref{appendix:data}). A checkpoint's AUROC is the mean over its generation
runs; 41 impression-conditioned checkpoints have two.

\paragraph{Real-image reference.}
Applying the same procedure to the 556 real evaluation images gives the real-image
AUROC reference (Table~\ref{tab:judge_auroc}). Its 95\% intervals, shown as red bands in
the AUROC panels of Figures~3--6, come from 1,000 bootstrap resamples of images, drawn separately among positives and negatives so that positive counts stay
fixed, with ranks recomputed in each resample; we report percentile intervals.
Because some patients contribute several images (median two), these intervals do not
account for within-patient correlation and may be somewhat narrow. The reference
measures classifier discrimination on real images; matching or exceeding it does not
establish equivalent or superior clinical fidelity (Appendix~\ref{appendix:c3}).

\begin{sidewaystable}
\centering
\caption{Real-image AUROC of each judge and the panel on the 1,620 validation images
and on the 556 evaluation images, which form the real-image reference. R, M, A:
RAD-DINO, MedSigLIP, Ark+. Panel intervals are 95\% stratified bootstrap percentile
intervals over images.}
\label{tab:judge_auroc}
\begin{tabular}{l r ccc c r ccc c}
\toprule
 & \multicolumn{5}{c}{Validation} & \multicolumn{5}{c}{Evaluation (real reference)} \\
\cmidrule(lr){2-6}\cmidrule(lr){7-11}
Concept & $n_+$ & R & M & A & Panel & $n_+$ & R & M & A & Panel \\
\midrule
No Finding           & 570 & .877 & .875 & .889 & .886 [.869, .902] & 100 & .814 & .841 & .883 & .857 [.818, .894] \\
Pleural effusion     & 394 & .917 & .933 & .943 & .939 [.926, .950] & 151 & .843 & .884 & .908 & .894 [.865, .919] \\
Atelectasis          & 334 & .817 & .823 & .841 & .840 [.819, .863] & 100 & .755 & .763 & .764 & .777 [.730, .823] \\
Cardiomegaly         & 327 & .850 & .856 & .868 & .868 [.849, .887] & 127 & .838 & .837 & .860 & .863 [.831, .894] \\
Edema                & 186 & .910 & .916 & .922 & .922 [.908, .937] & 100 & .828 & .843 & .870 & .859 [.826, .891] \\
Pneumothorax         & 34  & .928 & .923 & .945 & .947 [.906, .973] & 43  & .869 & .803 & .955 & .900 [.857, .938] \\
Pulmonary congestion & 126 & .842 & .831 & .862 & .859 [.831, .886] & 100 & .841 & .861 & .883 & .878 [.847, .907] \\
Pneumonia            & 51  & .840 & .811 & .856 & .855 [.802, .904] & 91  & .782 & .788 & .831 & .820 [.774, .866] \\
Emphysema            & 89  & .919 & .929 & .933 & .936 [.912, .957] & 100 & .906 & .931 & .920 & .932 [.905, .955] \\
\bottomrule
\end{tabular}
\end{sidewaystable}

\paragraph{Agreement between judges.}
Across all 503 generation runs, each judge's AUROC correlates with the panel AUROC at
Pearson $r = 0.93$--$0.99$ per concept and format; because each judge contributes to
the panel and all judges improve with exposure, this overstates independent
agreement. At the largest-exposure checkpoint, every judge lies within 0.035 of the
panel except for pneumonia, where one judge per format lies 0.05--0.06 below it, so
no single judge drives the panel trajectories.
\subsection{Pooled Sigmoid Curves}
\label{appendix:richards}

\paragraph{Model.}
We describe learning with the Richards curve \citep{RICHARDS1959}, a generalized
sigmoid that allows asymmetric S-shaped trajectories. For concept $i$, with
$x = \log_{10} P_i$,
\begin{equation}
\label{eq:richards}
\widehat{\mathrm{AUROC}}_i(P_i) = 0.5 +
\frac{H_i - 0.5}{\left[1 + \nu_i\, e^{-k_i (x - x_{0,i})}\right]^{1/\nu_i}}.
\end{equation}
The lower asymptote is fixed at chance-level AUROC (0.5). The four parameters are the
upper plateau $H_i$, the steepness $k_i$, the inflection location $x_{0,i}$, and the
asymmetry $\nu_i$, with $\nu_i = 1$ giving a symmetric sigmoid. For $H_i > 0.5$,
$k_i > 0$, and $\nu_i > 0$, AUROC rises most steeply at $x = x_{0,i}$, so the
inflection exposure is
\begin{equation}
P_i^{\mathrm{infl}} = 10^{x_{0,i}}.
\end{equation}

\paragraph{Data.}
Each concept and conditioning format is fitted separately, using every checkpoint of
that format: 237 impression-conditioned and 225 keyword-conditioned checkpoints per
concept (Appendix~\ref{appendix:implementation}). Each checkpoint contributes one
equally weighted observation (Appendix~\ref{appendix:judges}). Exposure is
$P_i = U_i E$ rounded to an integer (Appendix~\ref{appendix:budgets}); every
checkpoint has $P_i \ge 1$, so none is excluded.

\paragraph{Estimation.}
We minimize a Huber loss on AUROC residuals (scale 0.05) by bounded trust-region
least squares (\texttt{scipy.optimize.least\_squares}). Bounds are
$H_i \in [0.5001, 1]$, $k_i \in [0.1, 25]$, $\nu_i \in [0.1, 10]$, and $x_{0,i}$
within one decade of the observed range of $\log_{10} P_i$. We run 16 starts
($x_{0,i}$ at the 0.2, 0.4, 0.6, and 0.8 quantiles of $\log_{10} P_i$;
$k_i \in \{1.5, 6\}$; $\nu_i \in \{0.5, 2\}$; $H_i$ at the 0.95 quantile of observed
AUROC) and keep the lowest objective; 120 additional starts did not improve any fit.
Fit quality is summarized by $R^2 = 1 - \mathrm{SS}_{\mathrm{res}}/\mathrm{SS}_{\mathrm{tot}}$
and root mean square error (RMSE, in AUROC units), both computed from the fitted
residuals over all observations; because the fit minimizes a Huber rather than a
squared loss, both are descriptive.

\paragraph{Reference crossings.}
With real-image reference AUROC $\tau_i$ (Appendix~\ref{appendix:judges}) and
$q_i = (\tau_i - 0.5)/(H_i - 0.5)$, the fitted curve reaches the reference at
\begin{equation}
\label{eq:crossing}
\log_{10} P_i^{\mathrm{cross}} = x_{0,i} -
\frac{1}{k_i}\ln\!\left(\frac{q_i^{-\nu_i} - 1}{\nu_i}\right).
\end{equation}
A crossing is in range when it falls within the concept's observed range of $P_i$,
and extrapolated otherwise; no crossing exists when $\tau_i \ge H_i$.

\paragraph{Interpretation.}
Inflections and crossings are descriptive point estimates under the fitted model: we
did not compute intervals for them or refit with a free lower asymptote
(Appendix~\ref{appendix:c2}), and they do not establish clinical equivalence
(Appendix~\ref{appendix:c3}). Fitted values and the sensitivity of constrained fits are
reported in Appendix~\ref{appendix:b1}.
\subsection{Extended Sigmoid Curves}
\label{appendix:extended}

\paragraph{Model.}
To test whether the curves predict training runs they were not fitted to, we let
three parameters of Eq.~\eqref{eq:richards} depend on the number of unique
concept-positive training images $U_i$. With $z = \log_{10}(U_i/U_{\mathrm{ref},i})$,
where $U_{\mathrm{ref},i}$ is the geometric mean of $U_i$ over the fitting runs,
\begin{align}
H_i(U) &= 0.5 + 0.5\,\sigma\!\left(h_i + \beta_{H,i}\, z\right), \\
k_i(U) &= k_{\mathrm{ref},i}\, e^{\beta_{k,i} z}, \\
x_{0,i}(U) &= a_i + \beta_{x,i}\, z,
\end{align}
where $\sigma$ is the standard sigmoid function and $\nu_i$ does not depend on
dataset size. Each concept and format has seven parameters, fitted independently;
setting all $\beta$ terms to zero recovers the pooled curve of
Appendix~\ref{appendix:richards}.

\paragraph{Fitting and held-out runs.}
We fit the model to the eight runs on 100\%, 25\%, 12.5\%, 3.13\%, 1.56\%, 0.39\%,
0.20\%, and 0.10\% of the data (170 impression- and 164 keyword-conditioned
checkpoints per concept) and hold out the runs on 50\%, 6.25\%, and 0.78\% (67 and 61
checkpoints). The held-out runs are every third dataset size, which keeps the
largest and smallest runs in the fit; every held-out $U_i$ therefore lies within the
fitted range, and the test evaluates interpolation across dataset sizes. Loss, scale,
and bounds follow Appendix~\ref{appendix:richards}, with 228 deterministic starts
derived from the fitting runs alone. The model form was fixed before its held-out
predictions were scored. Two earlier dataset-size-dependent variants had been scored
on the same held-out runs; the pooled curve, whose form was specified before any
held-out evaluation, provides a comparison unaffected by this.

\paragraph{Evaluation.}
For every held-out checkpoint we predict AUROC from its $U_i$ and $P_i$ and compute
held-out $R^2$ and RMSE, with the $R^2$ baseline taken as the mean of the held-out
observations being scored, pooled over the three held-out runs or per run. For
comparison, we fit the pooled curve of Appendix~\ref{appendix:richards}, with all
$\beta$ terms fixed at zero, to the same eight runs and evaluate it identically.
Results are reported in Appendix~\ref{appendix:b2}.

\paragraph{Distributional metrics.}
The same protocol, with the same fitting and held-out runs, is applied to the
distributional metrics of Section~3.4, computed in the BioViL-T embedding space
separately for concept-positive and concept-negative groups
(Appendix~\ref{appendix:metrics}). KID follows a power-law decay to a size-dependent floor,
\begin{equation}
\widehat{\mathrm{KID}}_i = F_i(U) + A_i(U)\, P_i^{-\alpha_i(U)},
\end{equation}
where $F_i$, $A_i$, and $\alpha_i$ each equal a reference value multiplied by
$e^{\beta z}$, fitted with a Huber loss scaled to a robust estimate of the residual
spread. Coverage uses the extended sigmoid above with its lower asymptote fixed at 0.
The Vendi ratio, which is not bounded by 1, uses a symmetric sigmoid ($\nu = 1$) with a free lower asymptote
\begin{equation}
\widehat{R}_i = L_i + \frac{G_i(U)}{1 + e^{-k_i(U)\,(\log_{10} P_i - x_{0,i}(U))}},
\end{equation}
where $L_i \ge 0$ is constant across $U$, $G_i$ equals a reference value multiplied
by $e^{\beta z}$, and $k_i$ and $x_{0,i}$ depend on $U$ as above.
Held-out $R^2$ is computed as for AUROC.

\paragraph{Using the curves.}
To anticipate learning for a concept with $U_i$ unique positive training images
within the fitted range (Table~\ref{tab:extended_params}), compute $P_i = U_i E$ for
the planned number of epochs $E$ and evaluate Eq.~\eqref{eq:richards} with the
parameters of Table~\ref{tab:extended_params}, or with the pooled parameters of
Table~\ref{tab:pooled_fits}, which predict held-out runs equally well
(Appendix~\ref{appendix:b2}). To estimate the exposure needed to reach a target AUROC
below the plateau, substitute the target for $\tau_i$ in Eq.~\eqref{eq:crossing}.
Predictions outside the fitted range of $U_i$, or beyond the observed exposure, are
extrapolations.
\subsection{Evaluation Metrics}
\label{appendix:metrics}

\paragraph{Embeddings.}
Distributional metrics are computed in the embedding space of BioViL-T
\citep{biovilt} (\texttt{microsoft/BiomedVLP-BioViL-T}, single-image mode), using
the 512-dimensional global image embedding before the projection head. Real and
synthetic images receive identical preprocessing (per-image intensity rescaling,
shorter side resized to 512, center crop to $448\times448$), and embeddings are
L2-normalized. Metrics are computed separately for concept-positive and
concept-negative groups: synthetic images generated from a group's evaluation cases
are compared with the real images of that group ($n_i$ images; Table~\ref{tab:eval_cohort}).

\paragraph{Metrics.}
For real embeddings $\{x_j\}_{j=1}^{n}$ and synthetic embeddings
$\{y_s\}_{s=1}^{m}$ of dimension $d$, KID \citep{kid2018} is the unbiased
estimate of the squared maximum mean discrepancy under a cubic polynomial kernel,
\begin{equation}
\mathrm{KID} = \frac{1}{n(n-1)}\sum_{j\neq j'} k(x_j, x_{j'})
+ \frac{1}{m(m-1)}\sum_{s\neq s'} k(y_s, y_{s'})
- \frac{2}{nm}\sum_{j,s} k(x_j, y_s),
\end{equation}
\begin{equation}
     k(x, y) = \left(\tfrac{x^\top y}{d} + 1\right)^3 .
\end{equation}
On normalized embeddings this kernel is dominated by the difference between mean
embeddings, which accounts for the small magnitude of the reported values. Coverage
\citep{naeem20a} is the fraction of real images with at least one synthetic image
within the distance from that real image to its fifth-nearest real neighbor in the
same group,
\begin{equation}
\mathrm{Coverage} = \frac{1}{n}\sum_{j} \mathbbm{1}\!\left[\min_s \lVert x_j - y_s \rVert
< \mathrm{NN}_5(x_j)\right].
\end{equation}
The Vendi score \citep{friedman2023the} is $\exp(-\sum_i \lambda_i \log \lambda_i)$,
where $\lambda_i$ are the eigenvalues of $K/m$ and
$K_{ab} = \exp(-\lVert y_a - y_b \rVert^2 / 2\sigma^2)$; the bandwidth $\sigma$ is the
median pairwise distance among the group's real images and is held fixed across all
checkpoints. The Vendi ratio divides the synthetic score by the real score computed in
the same way.

\paragraph{Subset size and references.}
Because all three metrics depend on set size, synthetic and reference sets are
compared at $m = \lfloor 0.8 \min(n_i, 500) \rfloor$ images. For each checkpoint we
report the median over 200 random subsets of $m$ synthetic images, each scored against
the full real group (Figure~6; Appendix~\ref{appendix:distributional_metrics}). The
real-image reference applies the same procedure to 1,000 subsets of $m$ real training
images of the same concept and group, which are patient-disjoint from the evaluation
cohort, and reports their median and 2.5th--97.5th percentiles. The real Vendi score
in the ratio is the median over 1,000 subsets of $m$ images from the real group, so
the ratio's reference is 1. The matched-compute comparison instead scores all
synthetic images of a group, with intervals described in Appendix~\ref{appendix:b4}.
\section{Extended Results}
\label{appendix:results}
\subsection{Pooled Sigmoid Fits}
\label{appendix:b1}

\begin{figure}[htbp]
\centering
\includegraphics[width=\textwidth]{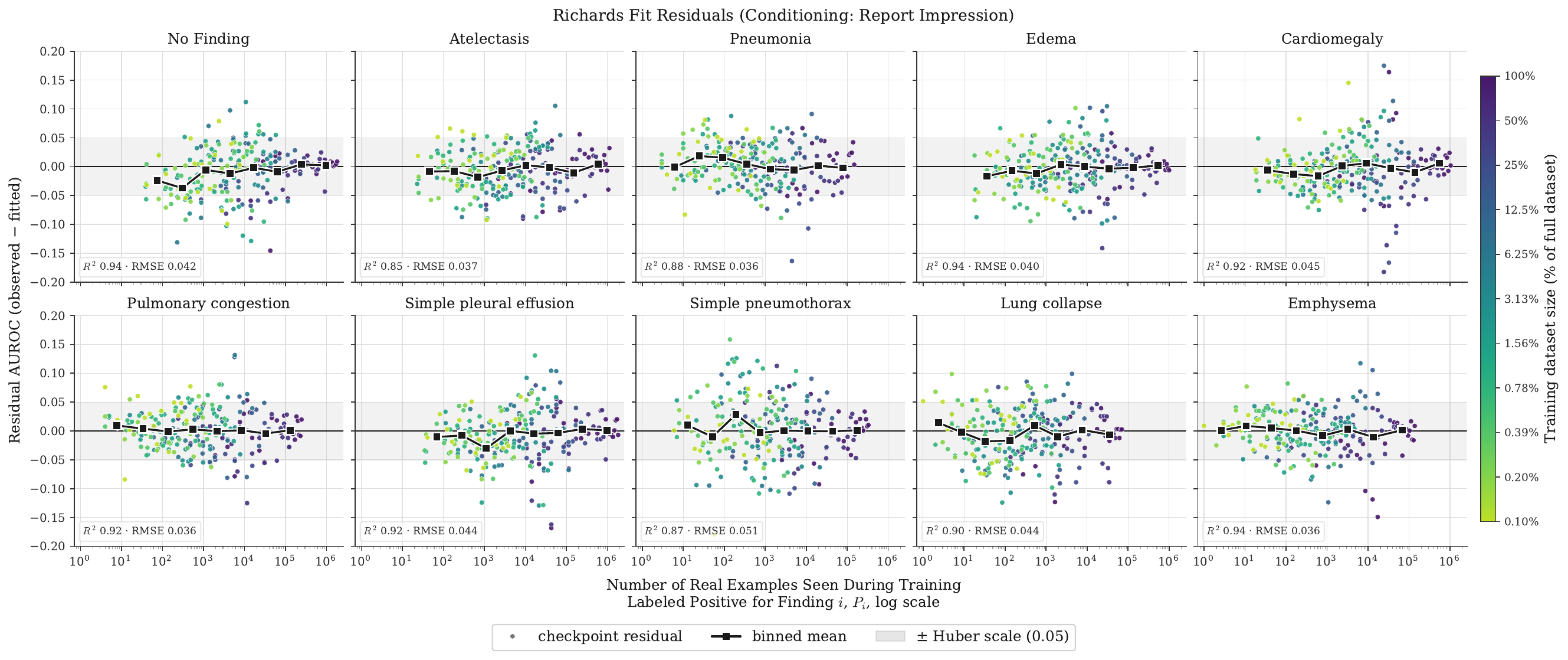}
\caption{Residuals (observed minus fitted AUROC) of the pooled sigmoid fits for
impression conditioning. Black squares show mean residuals in eight equal-width bins
of $\log_{10} P_i$, plotted at each bin's mean exposure; bins with fewer than five
checkpoints are omitted. The grey band marks $\pm 0.05$, the Huber scale.}
\label{fig:residuals}
\end{figure}

Table~\ref{tab:pooled_fits} reports the pooled fits and their landmarks for
impression conditioning, and Figure~\ref{fig:residuals} shows their residuals.

\begin{table}[htbp]
\centering
\caption{Pooled sigmoid fits for impression-conditioned generation (237 checkpoints
per concept; lower asymptote fixed at 0.5). $H$: upper plateau; $k$: steepness;
$x_0$: $\log_{10}$ exposure at the inflection; $\nu$: asymmetry;
$P^{\mathrm{infl}} = 10^{x_0}$; $\tau$: real-image reference AUROC;
$P^{\mathrm{cross}}$: exposure at which the fit reaches $\tau$. RMSE in AUROC units.
All crossings lie within the observed exposure range except where marked.
$^\dagger\nu$ at its lower bound (0.1). $^\ddagger$Plateau exceeds $\tau$ by less than
0.001; the crossing is extrapolated far beyond the observed range.}
\label{tab:pooled_fits}
\setlength{\tabcolsep}{4pt}
\begin{tabular}{l rrrr rr r r r}
\toprule
Concept & $H$ & $k$ & $x_0$ & $\nu$ & $R^2$ & RMSE & $P^{\mathrm{infl}}$ & $\tau$ & $P^{\mathrm{cross}}$ \\
\midrule
No Finding           & 0.92 & 2.70 & 4.17 & 0.10$^\dagger$ & .94 & .042 & 14,680 & .857 & 71,170 \\
Pleural effusion     & 0.94 & 1.79 & 4.32 & 0.10$^\dagger$ & .92 & .044 & 20,830 & .894 & 328,800 \\
Atelectasis          & 0.83 & 1.29 & 4.57 & 0.10$^\dagger$ & .85 & .037 & 37,190 & .777 & 753,300 \\
Cardiomegaly         & 0.91 & 7.67 & 4.51 & 2.87           & .92 & .045 & 32,080 & .863 & 59,250 \\
Edema                & 0.89 & 3.37 & 4.08 & 0.29           & .94 & .040 & 12,050 & .859 & 70,690 \\
Pneumothorax         & 0.92 & 5.81 & 4.24 & 2.71           & .87 & .051 & 17,560 & .900 & 59,920 \\
Pulmonary congestion & 0.88 & 3.00 & 3.88 & 0.81           & .92 & .036 & 7,658  & .878 & 4,562,000$^\ddagger$ \\
Pneumonia            & 0.86 & 6.65 & 4.24 & 3.49           & .88 & .036 & 17,250 & .820 & 33,280 \\
Emphysema            & 0.95 & 8.99 & 4.14 & 2.24           & .94 & .036 & 13,660 & .932 & 31,440 \\
\bottomrule
\end{tabular}
\end{table}

For three concepts (No Finding, pleural effusion, and atelectasis), $\nu_i$ reaches
its lower bound of 0.1. The objective is nearly flat there: values of $\nu_i$ whose
objective lies within 1\% of the best change the fitted curve by at most 0.004 AUROC
within the observed range, although we did not refit with a lower bound below 0.1. A
symmetric sigmoid ($\nu_i = 1$) fits all nine concepts almost as well (RMSE higher by
at most 0.0013); we did not fit power-law or total-exposure alternatives. Pulmonary
congestion's plateau exceeds its reference by less than 0.001, and plateaus at or
below the reference fit nearly as well, so the data do not determine whether its
curve reaches the reference.

\subsection{Held-Out Prediction}
\label{appendix:b2}

Pooled over the three held-out runs, held-out $R^2$ for the extended model is
0.87--0.96 (Table~\ref{tab:extended_eval}; Figure~\ref{fig:prediction}). Mean held-out
$R^2$ and RMSE (0.91 and 0.043) are close to the model's in-sample values on its
eight fitting runs (0.91 and 0.040). Per run, RMSE at 0.78\% (0.026--0.059) is
comparable to that at 50\% (0.029--0.073), but $R^2$ is lower at 0.78\%, where AUROC
varies over a narrower range; low $R^2$ there reflects little variance to explain
rather than larger errors. Table~\ref{tab:extended_params} lists the fitted
parameters.

A single pooled curve, with all $\beta$ terms fixed at zero and fitted to the same
eight runs, predicts the held-out runs equally well: its held-out $R^2$ is also
0.87--0.96, and its mean held-out RMSE differs from the extended model's by less than
0.0001 (Table~\ref{tab:extended_eval}). For keyword conditioning, the extended model
lowers mean held-out RMSE by only 1.7\%. Within the tested range, the predictive
information therefore lies in concept exposure: dataset size adds little once $P_i$
is known, consistent with the matched-compute comparison
(Appendix~\ref{appendix:b4}). For pneumonia and emphysema, the size effects in
Table~\ref{tab:extended_params} are poorly determined: near-optimal fits differ by up
to 0.048 AUROC on the held-out runs.

\begin{sidewaystable}
\centering
\caption{Extended sigmoid parameters for impression conditioning.
$H_{\mathrm{ref}} = 0.5 + 0.5\,\sigma(h)$ is the plateau at $U_{\mathrm{ref}}$;
predictions are interpolations within the listed range of $U_i$. Keyword-conditioned
parameters are released with the code. $^\dagger\nu$ at its lower bound (0.1).}
\label{tab:extended_params}
\begin{tabular}{l rrrrrrr r r}
\toprule
Concept & $H_{\mathrm{ref}}$ & $\beta_H$ & $k_{\mathrm{ref}}$ & $\beta_k$ & $a$ & $\beta_x$ & $\nu$ & $U_{\mathrm{ref}}$ & Range of $U_i$ \\
\midrule
No Finding           & .925 & $-$.026  & 2.89  & $-$.060 & 4.17 & .037    & 0.10$^\dagger$ & 2,829 & 119--114,172 \\
Pleural effusion     & .857 & .756     & 2.67  & $-$.194 & 4.18 & .170    & 0.20           & 2,741 & 120--114,728 \\
Atelectasis          & .700 & .591     & 2.00  & $-$.096 & 4.16 & .318    & 0.10$^\dagger$ & 1,735 & 71--70,365 \\
Cardiomegaly         & .872 & .278     & 6.04  & .198    & 4.31 & .058    & 1.67           & 1,475 & 52--64,987 \\
Edema                & .866 & .142     & 3.25  & .119    & 4.01 & .039    & 0.10$^\dagger$ & 1,453 & 63--62,584 \\
Pneumothorax         & .979 & $-$.895  & 5.54  & .020    & 4.29 & $-$.009 & 2.65           & 512   & 19--20,574 \\
Pulmonary congestion & .955 & $-$.720  & 1.63  & .349    & 3.86 & $-$.043 & 0.10$^\dagger$ & 342   & 12--15,449 \\
Pneumonia            & .974 & $-$1.166 & 3.99  & .301    & 4.47 & $-$.191 & 2.14           & 234   & 11--9,260 \\
Emphysema            & .754 & 1.357    & 22.28 & $-$.069 & 3.84 & .309    & 5.31           & 184   & 4--8,630 \\
\bottomrule
\end{tabular}
\end{sidewaystable}

\begin{sidewaystable}
\centering
\caption{Held-out evaluation for impression conditioning. Held-out $R^2$ pools the
three held-out runs; by-run values and in-sample $R^2$ (on the eight fitting runs)
are for the extended model. The pooled curve has no dependence on dataset size and is
fitted to the same eight runs.}
\label{tab:extended_eval}
\begin{tabular}{l cc ccc ccc c}
\toprule
 & \multicolumn{2}{c}{Held-out $R^2$} & \multicolumn{3}{c}{Held-out $R^2$ by run}
 & \multicolumn{3}{c}{Held-out RMSE by run} & In-sample \\
\cmidrule(lr){2-3}\cmidrule(lr){4-6}\cmidrule(lr){7-9}
Concept & Extended & Pooled & 50\% & 6.25\% & 0.78\% & 50\% & 6.25\% & 0.78\% & $R^2$ \\
\midrule
No Finding           & .943 & .940 & .958 & .880 & .829    & .031 & .053 & .043 & .941 \\
Pleural effusion     & .919 & .910 & .921 & .870 & .686    & .044 & .050 & .047 & .931 \\
Atelectasis          & .867 & .869 & .908 & .759 & .246    & .029 & .044 & .038 & .843 \\
Cardiomegaly         & .889 & .892 & .818 & .898 & .638    & .073 & .042 & .030 & .924 \\
Edema                & .933 & .933 & .911 & .944 & .637    & .045 & .034 & .044 & .936 \\
Pneumothorax         & .884 & .886 & .922 & .650 & .267    & .045 & .056 & .059 & .862 \\
Pulmonary congestion & .920 & .917 & .918 & .871 & .438    & .041 & .039 & .032 & .925 \\
Pneumonia            & .879 & .900 & .865 & .594 & .192    & .046 & .039 & .029 & .870 \\
Emphysema            & .955 & .955 & .966 & .668 & $-$.008 & .038 & .038 & .026 & .940 \\
\bottomrule
\end{tabular}
\end{sidewaystable}

Table~\ref{tab:metric_eval} reports held-out prediction of the distributional
metrics; as for AUROC, a pooled curve without size dependence stays within 0.03 of the
extended model's held-out $R^2$ for both metrics.

\begin{table}[htbp]
\centering
\caption{Held-out prediction of distributional metrics for impression conditioning,
concept-positive group (BioViL-T embeddings). KID RMSE in units of $10^{-3}$.}
\label{tab:metric_eval}
\begin{tabular}{l cc cc}
\toprule
 & \multicolumn{2}{c}{KID} & \multicolumn{2}{c}{Coverage} \\
\cmidrule(lr){2-3}\cmidrule(lr){4-5}
Concept & $R^2$ & RMSE & $R^2$ & RMSE \\
\midrule
No Finding           & .61 & .62 & .82 & .058 \\
Pleural effusion     & .75 & .37 & .80 & .077 \\
Atelectasis          & .65 & .41 & .85 & .068 \\
Cardiomegaly         & .67 & .39 & .86 & .074 \\
Edema                & .70 & .38 & .82 & .082 \\
Pneumothorax         & .71 & .45 & .67 & .138 \\
Pulmonary congestion & .67 & .39 & .79 & .078 \\
Pneumonia            & .76 & .36 & .88 & .080 \\
Emphysema            & .57 & .54 & .85 & .060 \\
\bottomrule
\end{tabular}
\end{table}

\subsection{Text-Conditioning Format}
\label{appendix:b3}

\begin{figure}[htb]
\centering
\includegraphics[width=\textwidth, trim=0 0 0 0]{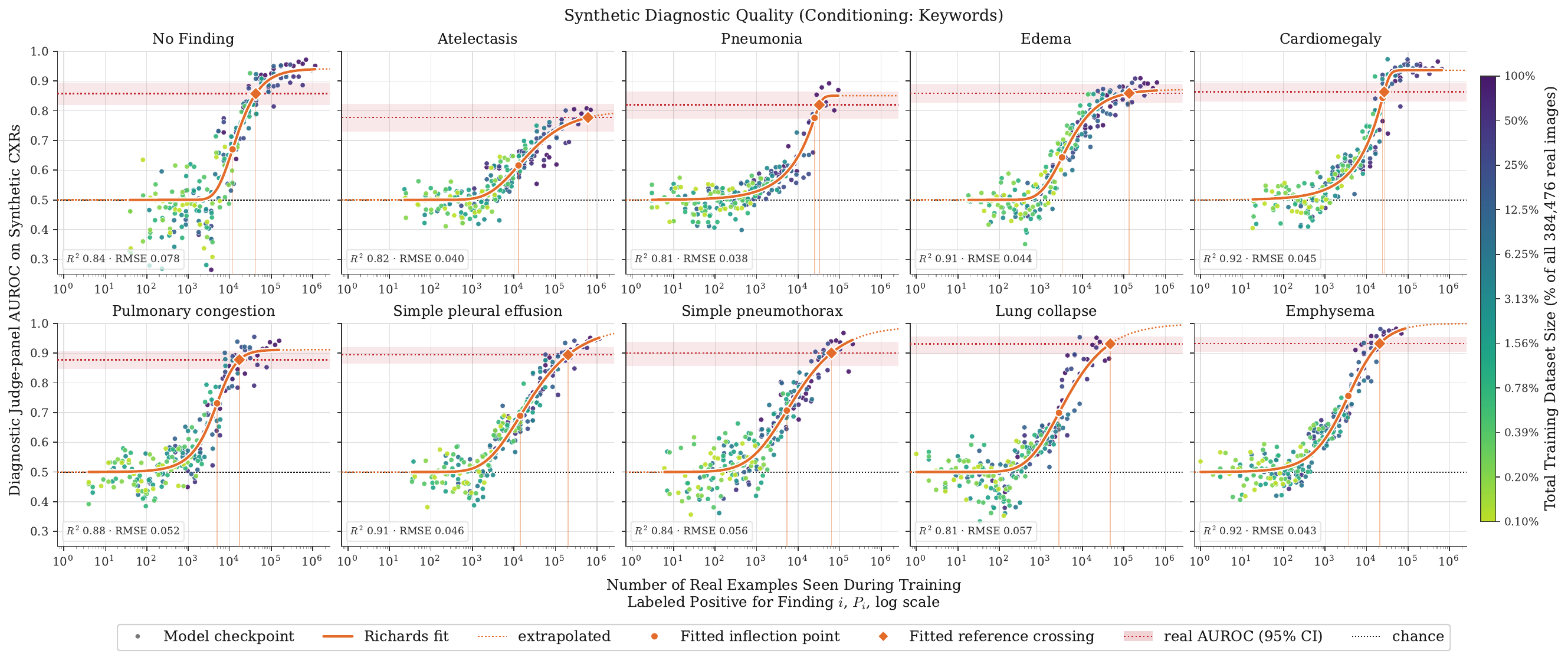}
\caption{Pooled sigmoid fits for keyword-conditioned generation. Each point is the
judge-panel AUROC of one checkpoint (225 per concept); color indicates training
dataset size. Markers show the fitted inflection point and reference crossing; the
shaded band shows the real-image reference AUROC with its 95\% interval.}
\label{fig:keyword_richards}
\vspace{-3mm}
\end{figure}

Keyword-conditioned curves are fitted to all 225 keyword-conditioned checkpoints
(Figure~\ref{fig:keyword_richards}). For the comparison in Section~3.3, the
impression-conditioned curves are refitted on the same 225 checkpoints, excluding the
12 extension checkpoints that have no keyword counterpart
(Appendix~\ref{appendix:implementation}); both formats use the same real-image
reference. Table~\ref{tab:format_landmarks} compares the landmarks.

Keyword prompts move the fitted inflection to lower exposure for eight of nine
concepts, by factors of 1.25 to 3.76, most for emphysema, edema, and pneumothorax;
pneumonia's keyword inflection lies 1.34 times later. Seven concepts reach their
reference within the observed range under both formats: atelectasis's impression
crossing is extrapolated, and pulmonary congestion's impression plateau lies below
its reference. Of the seven, five reach the reference with 1.14 to 2.11 times less
exposure under keyword prompts, whereas edema and pneumonia need more. Edema's
keyword curve rises earlier but plateaus only 0.012 above its reference, so it
reaches the reference later.

These per-concept differences are imprecise: 10 of the 18 fits reach a parameter
bound, including the keyword fits behind the two largest inflection shifts
(emphysema, $H = 1$; edema, $\nu = 0.1$), and pneumothorax's impression plateau lies
only 0.006 above its reference. We did not compute intervals for the landmarks, so
Table~\ref{tab:format_landmarks} is descriptive.

\begin{sidewaystable}
\centering
\caption{Landmarks of the pooled sigmoid fits under impression (I) and keyword (K)
conditioning, both fitted on the same 225 checkpoints per concept. Ratios are
impression over keyword exposure, so values above 1 mean keyword prompts reach the
landmark with less exposure. $^a$Extrapolated beyond the observed range.
$^b$Impression plateau only 0.006 above $\tau$. $^c$Impression plateau below $\tau$;
no crossing.}
\label{tab:format_landmarks}
\begin{tabular}{l cc c rrr rrr}
\toprule
 & \multicolumn{2}{c}{$H$} & & \multicolumn{3}{c}{$P^{\mathrm{infl}}$}
 & \multicolumn{3}{c}{$P^{\mathrm{cross}}$} \\
\cmidrule(lr){2-3}\cmidrule(lr){5-7}\cmidrule(lr){8-10}
Concept & I & K & $\tau$ & I & K & Ratio & I & K & Ratio \\
\midrule
No Finding           & .916 & .942  & .857 & 14,600 & 11,700 & 1.25 & 71,600        & 42,400  & 1.69 \\
Pleural effusion     & .945 & .991  & .894 & 21,000 & 14,100 & 1.49 & 321,000       & 201,000 & 1.60 \\
Atelectasis          & .818 & .801  & .777 & 33,300 & 12,900 & 2.59 & 1,010,000$^a$ & 607,000 & --- \\
Cardiomegaly         & .897 & .937  & .863 & 33,200 & 24,300 & 1.36 & 56,200        & 26,600  & 2.11 \\
Edema                & .887 & .871  & .859 & 12,000 & 3,230  & 3.71 & 70,500        & 134,000 & 0.53 \\
Pneumothorax         & .907 & .992  & .900 & 17,700 & 5,340  & 3.31 & 72,600$^b$    & 63,400  & 1.14 \\
Pulmonary congestion & .869 & .911  & .878 & 7,680  & 4,950  & 1.55 & ---$^c$       & 17,000  & --- \\
Pneumonia            & .844 & .851  & .820 & 18,600 & 24,900 & 0.75 & 30,300        & 32,400  & 0.93 \\
Emphysema            & .946 & 1.000 & .932 & 13,700 & 3,630  & 3.76 & 32,200        & 20,700  & 1.56 \\
\bottomrule
\end{tabular}
\end{sidewaystable}

A comparison that does not depend on the fits supports the shift
(Table~\ref{tab:paired_delta}). At each of the 225 matched checkpoints we compute the
keyword-minus-impression AUROC difference and summarize each concept by its median,
with 95\% intervals from 1,000 patient-cluster bootstrap resamples applied identically
to both formats. Keyword conditioning yields higher AUROC for seven of nine concepts
with intervals excluding zero ($+0.035$ $[+0.029, +0.042]$ averaged over concepts);
the difference is near zero for pneumonia, and for all concepts in the lowest third
of exposure, where both formats are close to chance. Because several keyword plateaus
are also higher, this difference alone does not separate an earlier rise from a
higher plateau. The intervals reflect evaluation sampling only and are conditional on
the single training run per dataset size and format.

\begin{table}[htbp]
\centering
\caption{Paired AUROC difference (keyword minus impression) across the 225 matched
checkpoints. Median over checkpoints with 95\% patient-cluster bootstrap interval,
and medians within thirds of each concept's exposure range.}
\label{tab:paired_delta}
\begin{tabular}{l c ccc}
\toprule
 & & \multicolumn{3}{c}{By exposure third} \\
\cmidrule(lr){3-5}
Concept & Median $\Delta$ [95\% CI] & Low & Middle & High \\
\midrule
No Finding           & $+$.020 [$-$.003, $+$.042] & $-$.020 & $+$.001 & $+$.039 \\
Pleural effusion     & $+$.032 [$+$.018, $+$.048] & $+$.002 & $+$.068 & $+$.030 \\
Atelectasis          & $+$.027 [$+$.011, $+$.041] & $-$.006 & $+$.034 & $+$.036 \\
Cardiomegaly         & $+$.047 [$+$.039, $+$.061] & $+$.006 & $+$.076 & $+$.073 \\
Edema                & $+$.034 [$+$.022, $+$.053] & $-$.005 & $+$.125 & $+$.017 \\
Pneumothorax         & $+$.027 [$+$.014, $+$.049] & $-$.014 & $+$.039 & $+$.078 \\
Pulmonary congestion & $+$.028 [$+$.015, $+$.051] & $-$.022 & $+$.029 & $+$.090 \\
Pneumonia            & $-$.003 [$-$.026, $+$.012] & $-$.026 & $-$.002 & $+$.013 \\
Emphysema            & $+$.068 [$+$.041, $+$.093] & $-$.004 & $+$.076 & $+$.170 \\
\bottomrule
\end{tabular}
\end{table}

\subsection{Matched-Compute Comparison}
\label{appendix:b4}

\begin{figure}[htb]
\centering
\includegraphics[width=\textwidth, trim=0 0 0 0]{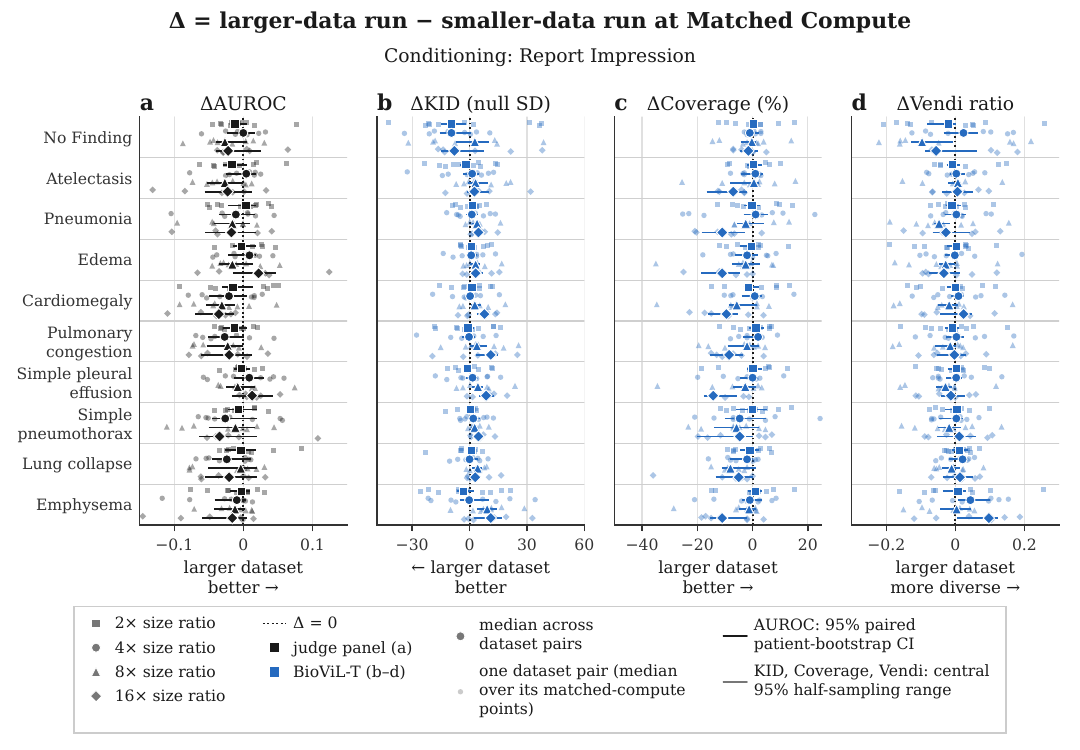}
\caption{Unique training data versus repetition at matched compute, impression
conditioning. Differences are the larger-dataset run minus the smaller-dataset run at
matched numbers of image presentations, for size ratios of 2, 4, 8, and 16. Faint
marks are pair medians over budgets; large marks are medians across pairs, with 95\%
patient-bootstrap intervals (AUROC, judge panel) or central 95\% half-sampling ranges
(KID, coverage, Vendi ratio; concept-positive group, BioViL-T embeddings). $\Delta$KID
is in units of the real-versus-real null standard deviation and $\Delta$coverage in
percentage points.}
\label{fig:forest}
\end{figure}

\paragraph{Design.}
To test whether additional unique images improve synthetic image quality at fixed
compute, we compare runs whose dataset sizes differ by factors of 2, 4, 8, and 16
within each conditioning format, pairing each run with the runs one to four sizes smaller (10, 9, 8, and 7 pairs per ratio). Budgets are the larger run's checkpoints
nearest to 1, 2, 4, \ldots\ passes over its dataset, from its first full pass to the
smaller run's last checkpoint. The smaller run is matched at the same number of image
presentations $T$ (the same optimizer step or one step apart), without interpolation,
and has therefore completed proportionally more epochs; this gives one to six budgets
per pair. For each pair we take the median difference (larger minus smaller) over its
budgets and summarize each ratio by the median across pairs.

\paragraph{Uncertainty.}
AUROC intervals come from the patient-cluster bootstrap of
Appendix~\ref{appendix:b3} (1,000 resamples), applied identically to both runs of a
pair. Ranges for KID, coverage, and the Vendi ratio come from 400 half-samples of 107
of the 214 evaluation patients, halving both the real and the synthetic sets. In each
draw the full summary is recomputed, from budget differences through pair medians to
the median across pairs, and we report its 2.5th--97.5th percentiles; the
half-sampling ranges are unscaled stability ranges rather than confidence intervals.
KID differences are expressed in units of the standard deviation of 1,000
real-versus-real KIDs, each comparing a concept's real evaluation images with an
equal number of real training images. All intervals reflect evaluation sampling only
and are conditional on one training run per dataset size and format.

\paragraph{Results.}
Summary AUROC differences are small and mostly negative, that is, slightly favoring
the smaller dataset: the median across concepts is $-0.007$, $-0.010$, $-0.016$, and
$-0.021$ at the 2-, 4-, 8-, and 16-fold ratios (Figure~\ref{fig:forest}). Of the 36
concept--ratio summaries, four have intervals excluding zero, all favoring the smaller
dataset (cardiomegaly at 8$\times$ and 16$\times$; atelectasis and pulmonary
congestion at 8$\times$). Under keyword conditioning, five intervals favor the smaller
dataset and one the larger. At the 8- and 16-fold ratios, larger datasets also have
higher KID and lower coverage for most concepts, while differences in the Vendi ratio
are mostly near zero, indicating no consistent gain in effective diversity. Two
features limit these comparisons. Larger ratios are observed only at earlier compute,
because the window ends at the smaller run's last checkpoint (at most four passes over
the larger dataset at 16$\times$, against 32 at 2$\times$), so ratio and compute are
confounded. Within a pair, differences at different budgets often disagree in sign.
Within the evaluated runs and budgets, more unique training images therefore provide
no consistent advantage over additional epochs on smaller datasets.
\subsection{Extended Distribution Metrics Results}
\label{appendix:distributional_metrics}

Table~\ref{tab:distributional_summary} extends the cardiomegaly example of
Section~3.4 to all nine concepts, for impression conditioning and concept-positive
prompts in BioViL-T space, with metrics computed as in Figure~6
(Appendix~\ref{appendix:metrics}). Values are taken at the largest exposure, from the
100\% run: the fitted curve at its final checkpoint, and the range over its
checkpoints from epoch 10 to 16, which vary considerably (e.g., 0.39--0.73 for
cardiomegaly coverage).

At the largest exposure, AUROC meets or exceeds its real-image reference for all
nine concepts, whereas coverage lies below the lower bound of its reference band for
all nine, by 0.13 (pneumothorax) to 0.35 (pleural effusion); every 100\%-run
checkpoint from epoch 10 onward also lies below the band. KID remains above the upper
bound of its reference for all nine concepts; for No Finding and emphysema it is
still decreasing at the largest exposure, but their fitted floors also lie above the
reference. The Vendi ratio is 0.85--1.29, so the coverage gap does not reflect
collapsed diversity. In other runs, single checkpoints reach the reference
band for coverage (pneumothorax and pneumonia) and KID (pneumonia).

\begin{sidewaystable}
\centering
\caption{Diagnostic alignment and distributional metrics at the largest exposure
(100\% run; impression conditioning, concept-positive prompts, BioViL-T embeddings).
AUROC is the final checkpoint's value, with the real-image reference $\tau$ in
parentheses. Coverage and KID give the fitted value at the final checkpoint and, in
parentheses, the range over checkpoints from epoch 10 to 16; fitted values can fall
outside this range because each curve is fitted across runs. References give the
median and 95\% range over real-versus-real subsets. The Vendi ratio gives the median
and range over the same checkpoints. KID in units of $10^{-3}$.}
\label{tab:distributional_summary}
\setlength{\tabcolsep}{4pt}
\begin{tabular}{l c cc cc c}
\toprule
 & & \multicolumn{2}{c}{Coverage} & \multicolumn{2}{c}{KID} & \\
\cmidrule(lr){3-4}\cmidrule(lr){5-6}
Concept & AUROC ($\tau$) & Synthetic & Reference & Synthetic & Reference & Vendi ratio \\
\midrule
No Finding           & .925 (.857) & .588 (.480--.700) & .900 [.810, .970]  & .336 (.159--.273)  & .005 [$-$.008, .034] & 1.29 (1.12--1.40) \\
Pleural effusion     & .923 (.894) & .427 (.358--.543) & .854 [.781, .921]  & .715 (.574--.941)  & .076 [.041, .122]    & 0.91 (0.86--0.96) \\
Atelectasis          & .820 (.777) & .511 (.440--.700) & .880 [.800, .960]  & .688 (.456--.779)  & .021 [$-$.001, .061] & 1.05 (0.96--1.13) \\
Cardiomegaly         & .908 (.863) & .551 (.394--.732) & .882 [.795, .945]  & .729 (.412--.882)  & .060 [.022, .120]    & 0.94 (0.90--1.05) \\
Edema                & .880 (.859) & .517 (.350--.610) & .850 [.750, .940]  & .775 (.530--1.291) & .074 [.031, .140]    & 0.85 (0.69--0.94) \\
Pneumothorax         & .928 (.900) & .687 (.547--.791) & .930 [.814, 1.000] & .568 (.365--.756)  & .057 [$-$.005, .160] & 0.95 (0.90--1.02) \\
Pulmonary congestion & .894 (.878) & .460 (.350--.650) & .880 [.790, .950]  & .738 (.439--.913)  & .018 [$-$.005, .059] & 0.98 (0.82--1.11) \\
Pneumonia            & .863 (.820) & .589 (.473--.670) & .846 [.725, .923]  & .504 (.430--.638)  & .070 [.014, .161]    & 1.08 (1.03--1.17) \\
Emphysema            & .957 (.932) & .504 (.410--.590) & .750 [.660, .830]  & .533 (.276--.486)  & .038 [.004, .101]    & 1.27 (1.21--1.40) \\
\bottomrule
\end{tabular}
\end{sidewaystable}

\begin{figure}[htbp]
\centering
\includegraphics[width=0.9\textwidth]{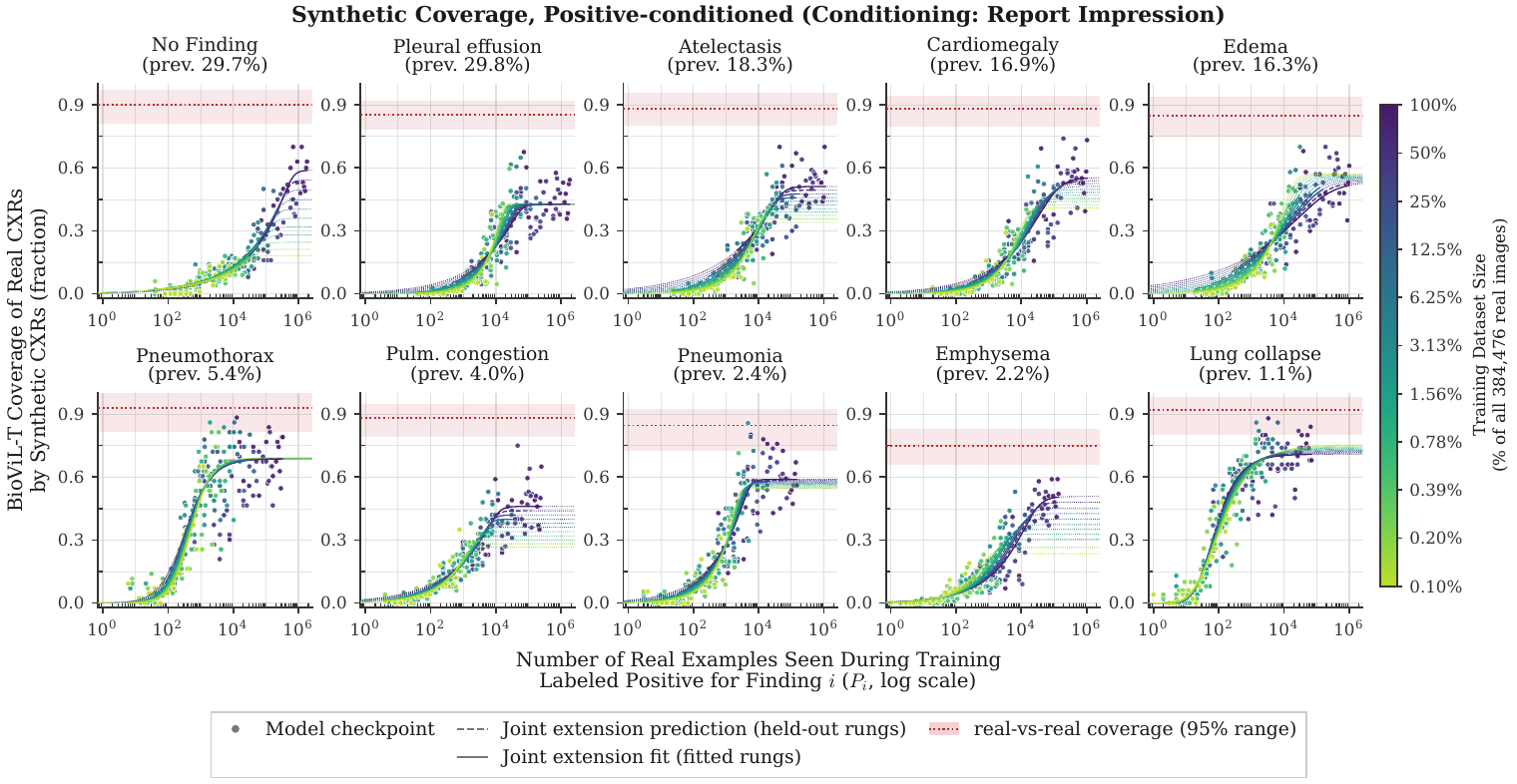}
\caption{Coverage of real-image variation against concept exposure (impression
conditioning, concept-positive prompts, BioViL-T embeddings). Points are checkpoints
colored by training dataset size; solid lines are fits for the fitting runs, dashed
lines are predictions for the held-out runs, and the shaded band is the real-image
reference (median and 95\% range).}
\label{fig:allfits_coverage}
\end{figure}

\begin{figure}[htbp]
\centering
\includegraphics[width=0.9\textwidth]{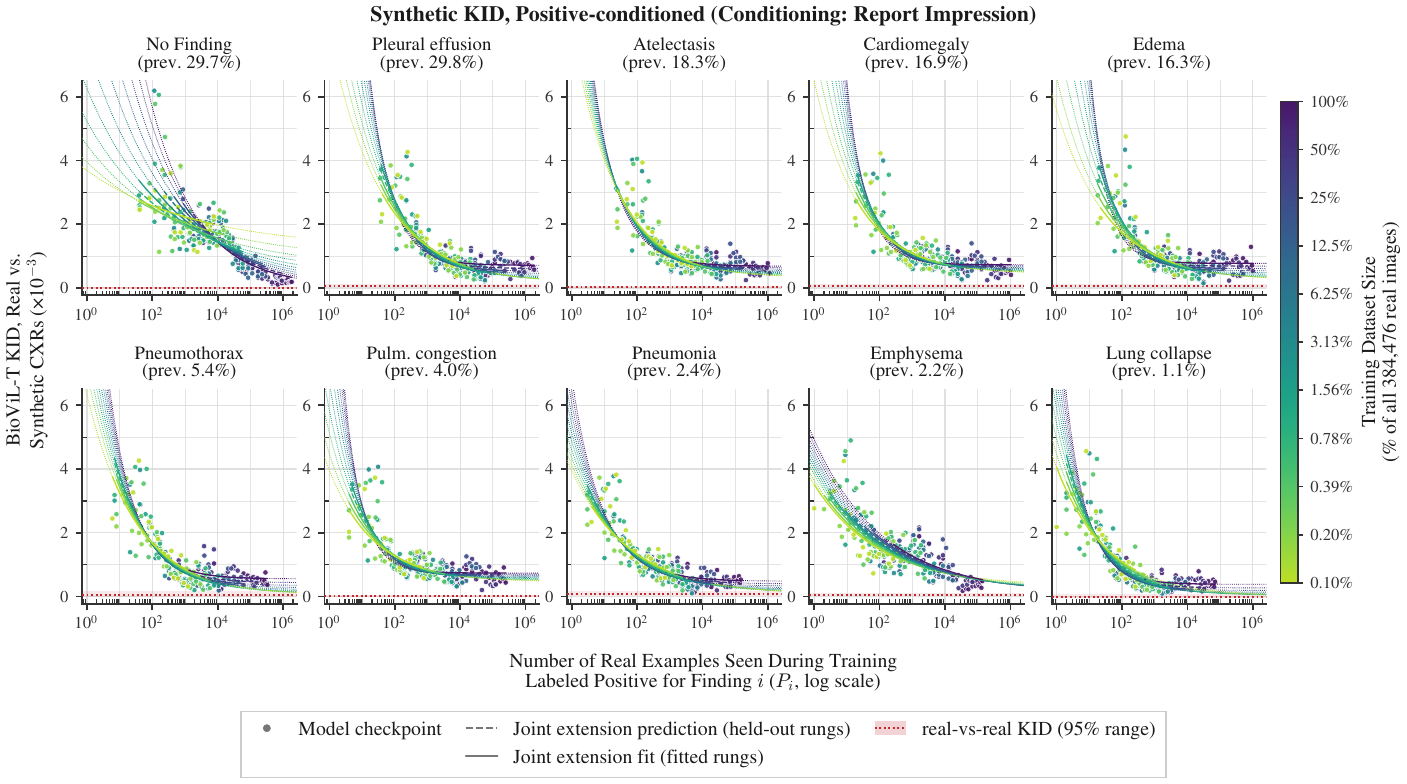}
\caption{KID against concept exposure, shown as in
Figure~\ref{fig:allfits_coverage}; KID in units of $10^{-3}$.}
\label{fig:allfits_kid}
\end{figure}

\begin{figure}[htbp]
\centering
\includegraphics[width=0.9\textwidth]{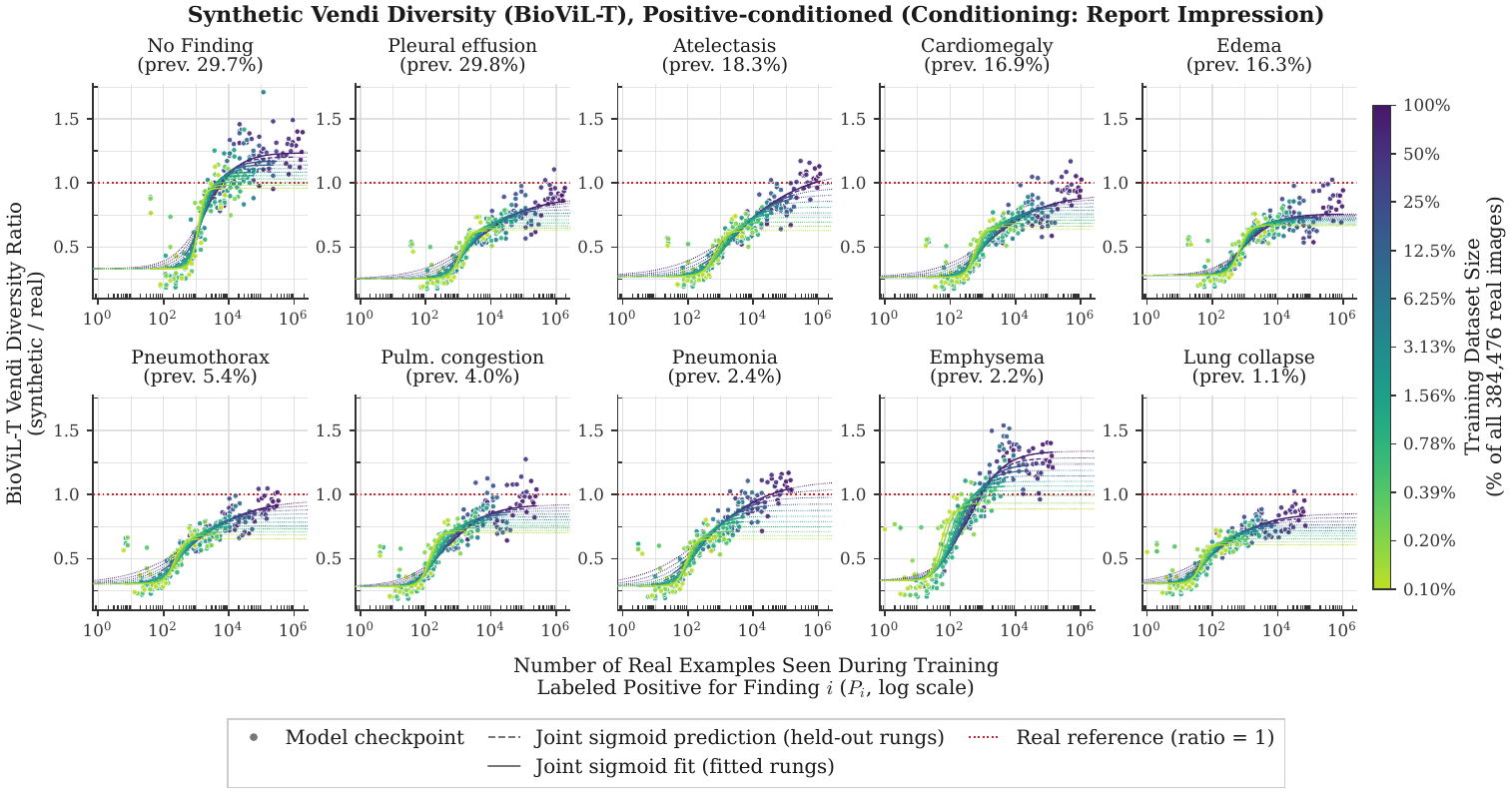}
\caption{Vendi ratio (synthetic over real) against concept exposure, shown as in
Figure~\ref{fig:allfits_coverage}. The reference line at 1 marks equal effective
diversity; there is no reference band.}
\label{fig:allfits_vendi}
\end{figure}

Figures~\ref{fig:allfits_coverage}--\ref{fig:allfits_vendi} show the full
trajectories, including predictions for the held-out runs. For seven of nine concepts,
KID falls mainly below $10^3$ concept-positive presentations, before the AUROC
inflection (Table~\ref{tab:pooled_fits}), consistent with generic radiograph appearance
being learned before the concept itself; for No Finding and emphysema, KID continues
to decrease across the observed range.

For concept-negative prompts, coverage lies below its reference at every checkpoint
and KID above it at the largest exposure for all nine concepts, with synthetic sets
more diverse than real ones (Vendi ratio 1.13--1.25). Under keyword conditioning, KID
remains above its reference for all nine concepts and coverage below it for eight;
pneumothorax's final checkpoint falls inside its wide reference band, although its
fitted value does not.

\section{Extended Discussion}
\label{appendix:discussion}

\subsection{Possible explanations for concept-specific learning}
\label{appendix:c1}

The exposure a concept requires does not track its prevalence (Section~\ref{sec:characterize}). The
fitted curves instead differ in steepness and plateau (Table~\ref{tab:pooled_fits}),
which may reflect how distinctive each concept is on a radiograph and how reliably reports label it, as well as how well the judges recognize it: panel
validation AUROC ranges from 0.84 (atelectasis) to 0.95 (pneumothorax;
Table~\ref{tab:judge_auroc}), and weaker judges may lower both the real-image
reference and the attainable plateau. Studies of inter-reader agreement offer indirect support. Concepts with
steep curves and early refrence crossings have distinctive, often global image cues. Emphysema, with
the sharpest transition ($k = 8.99$) and highest plateau (AUROC=0.95), is diagnosed mainly
from lung shape, with high accuracy and agreement for established emphysema but poor sensitivity to mild forms \citep{Miniati2008}, so report-positive cases are likely
conspicuous. Pneumothorax is frequently missed on supine radiographs
\citep{Ball2006}, so the pneumothoraces that reports label positive tend to be
visible ones. Cardiomegaly reflects global heart size, although anteroposterior
projection magnifies it \citep{Chon2011}.

Conversely, the concepts with the lowest plateaus and references are those on which
readers agree least. Atelectasis had the lowest inter-reader agreement of all labels
in one annotation study \citep{Diagnostics2022} and is often reported alongside
consolidation \citep{Irvin2019}; here it has the lowest reference (real AUROC=0.78), the lowest
fitted plateau (AUROC=0.83), and the shallowest curve ($k = 1.29$). Agreement on pneumonia
infiltrates is fair to moderate and weakest among positive cases
\citep{Albaum1996,Hopstaken2004}, and pneumonia has the most evaluation prompts
stating it as uncertain (15\%; Appendix~\ref{appendix:data}); because its reference is
correspondingly low, it nonetheless crosses early. Pulmonary congestion and edema lie
on a severity continuum, and readers agree less on congestion from radiographs than
from CT \citep{Miger2024}; pulmonary congestion's plateau barely reaches its
reference.

Pleural effusion is an intermediate case. Readers agree comparatively well on its
presence \citep{Diagnostics2022}, but its appearance changes with patient position:
fluid that blunts the costophrenic angle on upright films appears on supine films as
increased lower-zone density \citep{Woodring1984}, and supine detection is only
moderately sensitive \citep{Ruskin1987}. This heterogeneity may contribute to its
shallow curve and late crossing despite a high plateau. These explanations remain
hypotheses: inter-reader agreement is indirect evidence about the judges and the generative
model, the study does not isolate these factors, and fitted plateaus should be
interpreted relative to each concept's real-image reference.

\subsection{Interpreting exposure, repetition, and fitted landmarks}
\label{appendix:c2}

Concept exposure combines unique image counts and repeated presentations. Two analyses
separate them within the tested range: at matched compute, larger datasets offer no
consistent advantage over more epochs on smaller ones (Appendix~\ref{appendix:b4}),
and a single exposure curve predicts held-out runs as well as one whose parameters
depend on dataset size (Appendix~\ref{appendix:b2}). Neither result establishes a
general exchange rate between unique images and repeated epochs or a minimum number
of unique images. Larger size ratios are observed only at earlier compute, so the
slight advantage of smaller datasets at those ratios cannot be separated from compute
window; the held-out test evaluates interpolation only, and behavior beyond the
tested dataset sizes and budgets is unknown. 
Within a concept, concept exposure and total image presentations are nearly collinear in this design: because the nested subsets are random draws, the prevalence $U_i/N$ is close to constant across dataset sizes except in the smallest subsets (Table~\ref{tab:unique_positives}), so $P_i \approx (U_i/N)\,T$ (Eq.~\ref{eq:eq1}) and a curve in $P_i$ is approximately a curve in $T$ shifted along the log axis. The held-out tests therefore cannot distinguish the two predictors, and we did not fit total exposure separately. Across concepts, however, the two units differ. Converted to total presentations with full-dataset prevalence, fitted inflections span 4.9-fold in $P_i$ (7{,}658--37{,}190; Table~\ref{tab:pooled_fits}) but 14.5-fold in $T$ (about 49{,}000--716{,}000), so concept exposure aligns the onset of rapid improvement across concepts more closely than compute does. Reference crossings show no such tightening (24-fold in $P_i$ and 17-fold in $T$ across the eight in-range crossings), consistent with crossings also depending on each concept's plateau and reference (Appendix~\ref{appendix:c4}).

Inflections and reference crossings are descriptive landmarks under the fitted model
rather than validated training thresholds, and fitted plateaus do not show that every
run has converged. Several fits reach parameter bounds, pulmonary congestion's
impression crossing is not determined by the data, and we did not compute intervals
for the landmarks (Appendices~\ref{appendix:b1} and~\ref{appendix:b3}). All reported
intervals reflect evaluation sampling only: they do not capture variation across
generation seeds or training runs, and each configuration was trained once on a
single subset draw. Repeated training runs with independent subset draws are needed
to distinguish reproducible effects from variation associated with particular runs
and subsets.

\subsection{Diagnostic discrimination and clinical fidelity}
\label{appendix:c3}

Judge-panel AUROC measures how well synthetic images can be ranked by concept,
against labels extracted automatically from report impressions
(Appendix~\ref{appendix:data}). It does not verify severity, laterality, or
co-occurring findings in individual images, and it may reflect associated features or
exaggerated manifestations rather than faithful depiction. The real-image AUROC
is therefore a reference for classifier discrimination, not a clinical-quality
threshold: matching or exceeding it does not establish equivalent clinical fidelity.

The distributional metrics complement AUROC but depend on the representation space in which
they are computed, here BioViL-T embeddings (Appendix~\ref{appendix:metrics}).
Effective diversity can match that of real images without covering the same variation
(Appendix~\ref{appendix:distributional_metrics}). Radiologist assessment is needed to
evaluate clinical attributes beyond the measured concepts, and the usefulness of these
images for downstream augmentation remains untested.

\subsection{Candidate drivers and scope of the prompt conditioning comparison}
\label{appendix:c4}

Keyword prompts differ from report impressions in several ways, any of which may
contribute to the earlier rise in diagnostic alignment (Section~\ref{sec:prompts}); the experiment
does not isolate them. First, keyword prompts omit negated findings and other
descriptive text, which the text encoders of vision--language models handle poorly
\citep{Alhamoud2025}. Second, they are short: at least half of impressions exceed the
77-token context of the CLIP text encoders and are truncated there, whereas no
keyword prompt does (Appendix~\ref{appendix:implementation}). Third, they name each
concept with a fixed term in a fixed order, so a concept is always expressed by the
same tokens, whereas impressions describe it in varied wording. Both formats are
derived from the same impressions and labels and share the same view prefix, so these
differences are not confounded with view or label content.

Reference-crossing exposure depends jointly on curve location, shape, and plateau, so
an earlier inflection need not produce an earlier crossing: edema's keyword curve
rises earlier but plateaus only 0.012 above its reference and therefore reaches it
later (Appendix~\ref{appendix:b3}).

\subsection{Scope and generalization}
\label{appendix:c5}

The study fine-tunes one pretrained text-to-image model on chest radiographs and
evaluates nine concepts selected as described in Appendix~\ref{appendix:judges},
using labels extracted automatically from report impressions
(Appendix~\ref{appendix:data}). Each configuration was trained once on a single nested
subset draw (Appendix~\ref{appendix:c2}), and the conditioning comparison changes
training and generation prompts together (Appendix~\ref{appendix:c4}).
The fixed evaluation cohort of 556 images from 214 patients is stratified to target a
similar number of positives per concept rather than to reflect prevalence
(Appendix~\ref{appendix:data}), so results may depend on case composition and on the
judges used. Replication across architectures, training seeds, imaging modalities,
and expert-annotated evaluation cohorts is needed to assess how far concept-level
scaling laws generalize.

\stopcontents[appendix]

\end{document}